\documentclass[letterpaper]{article} 
\usepackage{aaai2027} 
\usepackage[hyphens]{url} 
\usepackage{graphicx} 
\usepackage{natbib} 
\usepackage{caption} 
\usepackage{booktabs}
\usepackage{amsmath}
\usepackage{amsfonts}
\usepackage{amsthm}
\usepackage{aliascnt}
\usepackage{xspace}

\newcommand{\sharedtheorem}[2]{%
  \newaliascnt{#1}{theorem}%
  \newtheorem{#1}[#1]{#2}%
  \aliascntresetthe{#1}%
}

\theoremstyle{plain}
\newtheorem{theorem}{Theorem}
\sharedtheorem{lemma}{Lemma}
\sharedtheorem{corollary}{Corollary}
\sharedtheorem{proposition}{Proposition}
\theoremstyle{definition}
\sharedtheorem{definition}{Definition}
\theoremstyle{remark}
\sharedtheorem{remark}{Remark}

\usepackage[capitalize]{cleveref}

\newcommand{\ours}{SurgFlow\xspace}

\title{SurgFlow: Discrete-Continuous Flow Matching \\for Plausible Surgical Scene Graphs}
\author{
    Pietro Palombini\textsuperscript{\rm 1},
    Azade Farshad\textsuperscript{\rm 2,3,4},
    Nassir Navab\textsuperscript{\rm 4,5,6},
    Yousef Yeganeh\textsuperscript{\rm 2,4,5}
}
\affiliations{
    \textsuperscript{\rm 1}National University of C\'ordoba\quad
    \textsuperscript{\rm 2}Aalto University\quad
    \textsuperscript{\rm 3}ELLIS Institute Finland\quad
    \textsuperscript{\rm 4}Technical University of Munich\\
    \textsuperscript{\rm 5}Munich Center for Machine Learning\quad
    \textsuperscript{\rm 6}ELLIS Unit Munich\\
    pietropalombini@gmail.com \quad \{azade.farshad, yousef.yeganeh\}@aalto.fi \quad nassir.navab@tum.de
}

\begin{document}

\maketitle

\begin{abstract}
Surgical scene graphs pair categorical semantics with continuous spatial layout, yet the distribution over scenes has not been modeled, so no prior exists to sample, complete, or query. We introduce SurgFlow, a hybrid flow matching framework that natively generates semantics and geometry. Node and edge labels evolve under continuous-time Markov chains, bounding boxes follow optimal-transport paths from noise, and a joint graph transformer captures their dependencies. Giving each modality its own noising time replaces the probability path with a probability surface over the unit square. We prove that the resulting sampler transports noise to data along any monotone clock across this surface, so conditioning and scoring reduce to inference-time clock choices. This yields exact population-level conditional samplers in both directions and, via a masked source, a scene-graph pseudo-likelihood. On Endoscapes-SG201, SurgFlow attains the best value on nine of eleven generation metrics (second on the other two), and the learned prior supplies synthetic graphs that improve relation prediction, separates corrupted from valid-but-unseen scenes, and ranks vision--language model predictions without reference annotations.
\end{abstract}

\begin{links}
    \link{Project Page}{https://sites.google.com/view/surgflow}
\end{links}

\section{Introduction}\label{sec:intro}
Surgical data science aims to improve interventional outcomes through computational analysis of procedural data~\cite{maier2017surgical,vercauteren2019cai4cai}, and as surgical robots move from teleoperation toward autonomy they need more than isolated recognition. Phase and event recognition~\cite{czempiel2020tecno,twinanda2017endonet,mostafa2025surgical}, instrument detection~\cite{nwoye2024surgitrack}, and instrument--tissue action triplets~\cite{nwoye2022rendezvous} each capture only one aspect of a frame. Scene graphs instead represent the full scene as a directed graph of labeled instrument and anatomy nodes with interaction edges that encode spatial layout and functional relationships~\cite{ozsoy2021multimodal}. They support Critical View of Safety assessment~\cite{mascagni2022ai}, workflow reasoning~\cite{murali2023latent,holm2023dynamic}, and graph-conditioned synthesis for robotic simulation~\cite{frisch2025surgrid,sivakumar2025sg2vid}.

In prior work, the scene graph is manually annotated or predicted from images \cite{ozsoy2021multimodal,islam2020learning}. The distribution over plausible configurations of instruments, anatomy, and interactions has not been modeled, and unconditional surgical scene graph generation remains unexplored. A learned prior $p(\mathcal{S})$ over scene graphs $\mathcal{S}$ has two uses. Sampling from it generates arbitrary numbers of annotated scenes where manual labeling is scarce and labor-intensive \cite{nwoye2023cholectriplet}, and under $p(\mathcal{S},\mathcal{I})=p(\mathcal{S})\,p(\mathcal{I}\mid\mathcal{S})$ over images $\mathcal{I}$ it completes the generative pipeline for unconditional surgical simulation~\cite{farshad2023scenegenie,yeganeh2025latent}. Querying the same prior scores a scene against learned surgical structure to flag invalid configurations and rank predicted graphs without reference annotations.

Unlike natural image datasets such as Visual Genome \cite{krishna2017visual}, which contain tens of thousands of noisy, long-tailed categories, surgical scenes are governed by compact vocabularies and strict compositional rules \cite{kim2025holistic}. For instance, a ``Clipper'' interacts with a ``Cystic Duct'' or ``Cystic Artery.'' This rule-governed structure makes the distribution tractable to learn, but it couples discrete semantics with continuous geometry so that scene content constrains spatial placement. Existing scene graph generators omit one side of this coupling, either relaxing categories into continuous space or modeling topology without geometry, and each omission causes specific generation errors.

We propose \textbf{SurgFlow}, a hybrid flow matching framework for surgical scene graph generation that models both modalities natively. Node and edge labels evolve under continuous-time Markov chains (CTMCs) that denoise discrete tokens, bounding boxes follow paths from Gaussian noise, and a joint graph transformer learns the coupling between them. Each modality carries its own noising time $(t,\tilde{t})$, defining a probability surface over the unit square. We prove that the coupled CTMC--ODE dynamics transport noise to data along any monotone clock. At the population level, fixing one clock at its boundary yields exact conditional samplers in both directions (semantics from geometry and geometry from semantics), and with a masked source, masking one token yields exact leave-one-out conditionals for pseudo-likelihood scoring. Because conditioning and scoring depend only on the inference-time clock, one unconditionally trained network handles generation, completion, and evaluation without retraining.

The same compactness that makes the distribution learnable also complicates evaluation. With so few classes, a generator can match distributional statistics by memorizing its training set, so we measure validity and structural novelty directly alongside fidelity.

\noindent \textbf{Contributions.} We (i) define the task of unconditional surgical scene graph generation; (ii) introduce a hybrid flow matching framework that natively models the mixed discrete-continuous structure of surgical scene graphs; (iii) develop the theory of the two-time probability surface and the scene-graph model built on it, proving transport along any monotone clock (\cref{thm:two_clock_transport}), exact population-level conditional sampling at the boundary clocks (\cref{cor:conditional_boundaries}), and leave-one-out token conditionals (\cref{prop:masked_conditional_recovery}); (iv) define validity and structural-novelty metrics for surgical scene graphs (AllValid, Discovery, NVP) and a surgical anomaly benchmark pairing locally plausible corruptions with valid-but-unseen hard negatives; and (v) empirically evaluate the learned prior in five roles: unconditional generation, cross-modal conditional generation in both directions, synthetic-data augmentation for downstream relation prediction, anomaly detection, and reference-free ranking of scene-graph predictions by vision--language models (VLMs).

\section{Related Work}\label{sec:related}
\noindent \textbf{Surgical and robotic scene graphs.}
In robotics, 3D and dynamic scene graphs unify semantic, spatial, and topological structure for planning and human-robot collaboration \cite{armeni20193d,rosinol20203d}. Surgical scene graphs \cite{ozsoy2021multimodal,kim2025holistic} extend instrument tracking and action-triplet recognition \cite{nwoye2024surgitrack,nwoye2022rendezvous,nwoye2020triplets,sharma2023triplet} to full-scene structure and support workflow reasoning \cite{murali2023latent,holm2023dynamic,koksal2024sangria} and Critical View of Safety assessment \cite{murali2025endoscapes,mascagni2022ai}. Vision--language models now predict such graphs directly \cite{zeng2025surgvlm}, though judging their outputs still requires expert references. None of these systems models the distribution the graphs are drawn from.

\noindent \textbf{Graph-conditioned surgical synthesis.}
Scene and action graphs condition image synthesis in natural scenes via sg2im \cite{johnson2018image} and its successors \cite{farshad2021migs,farshad2023scenegenie}, surgical image synthesis \cite{frisch2025surgrid}, video generation \cite{sivakumar2025sg2vid,yeganeh2024visage,biagini2025hierasurg,yeganeh2025movis}, and semantic editing \cite{dhamo2020semantic,farshad2022dispositionet,jahoda2024prism,koksal2025semantic}. All take the graph as given, whereas \ours learns the prior $p(\mathcal{S})$ over graphs.

\noindent \textbf{Scene graph generation.}
Unconditional scene graph generation for natural images has used variational autoencoders \cite{verma2022varscene} and autoregressive models \cite{garg2021unconditional}, though denoising models now lead the field. DiffuseSG \cite{xu2025diffusesg} generates scene graphs jointly with boxes. D3PM \cite{austin2021structured} and DiGress \cite{vignac2023digress} apply diffusion directly to categorical states for an exact discrete treatment, and DeFoG \cite{qin2024defog} further improves generation via discrete flow matching \cite{gat2024discrete,campbell2024generative}, the categorical extension of flow matching \cite{lipman2023flow}. Existing denoising generators each drop one side of the discrete-continuous coupling, since DiffuseSG relaxes categories into continuous space while the categorical graph models omit geometry. In molecular design, DrugFlow \cite{schneuing2025multidomain} pairs continuous flows with discrete-time Markov bridges on a single shared time.

\noindent \textbf{Conditioning and scoring.}
Conditioning an unconditional denoiser after training is typically approximate. Replacement methods such as RePaint \cite{lugmayr2022repaint} re-impose observed values at each step without sampling the exact conditional, and the standard alternative is to train a separate conditional model per pattern or conditioning pathway \cite{shafiei2026directional}. Shared-time multimodal denoisers \cite{xu2025diffusesg,schneuing2025multidomain} are never trained on states where one generated modality is clean and another is noisy. Although different noise levels are used empirically in continuous diffusion \cite{bao2023one} and protein co-design \cite{campbell2024generative}, existing flow-matching theory \cite{lipman2023flow,gat2024discrete,campbell2024generative} is established only for a single time variable. For scoring, existing graph denoisers provide only global losses or ELBOs and lack the per-token conditionals needed for pseudo-likelihood \cite{besag1975statistical,salazar2020masked}, while graph-level anomaly detection relies on one-class GNNs such as OCGIN \cite{zhao2023using} or graph-kernel neighborhoods \cite{shervashidze2011weisfeiler}. In \ours, we establish transport along any monotone clock on the two-time probability surface (\cref{thm:two_clock_transport}) and obtain both exact population-level conditional sampling between modalities (\cref{cor:conditional_boundaries}) and, via a masked source, per-token conditionals for scoring (\cref{prop:masked_conditional_recovery}).

\begin{figure*}[th]
  \centering
  \includegraphics{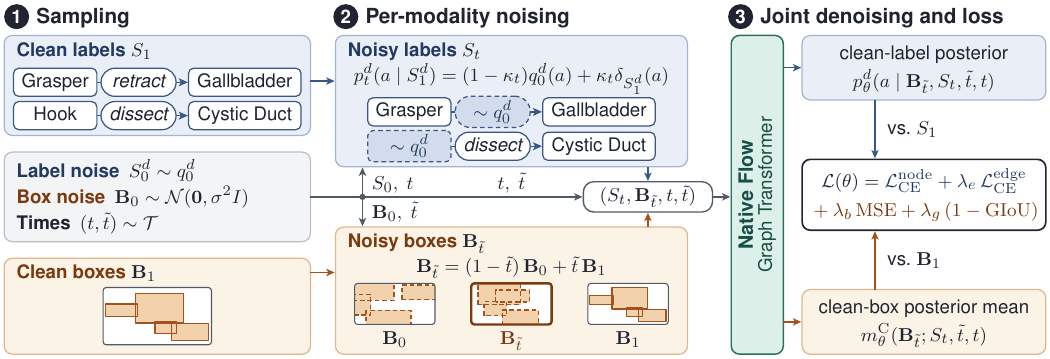}
  \caption{Overview of the training pipeline of \ours.}
  \label{fig:method_train}
\end{figure*}

\section{Method}\label{sec:method}
\noindent \textbf{Scene graph representation.}
Each node $v_i$ ($i\in\mathcal D_n=\{1,\dots,N\}$) carries an object type $o_i \in \mathcal S_o = \{1,\dots,C_o\}$ and a bounding box $\mathbf{b}_i = (c_x, c_y, w, h)$ with $c_x, c_y \in [0, 1]$ and $w, h \in (0, 1]$. Each directed edge $e_{ij}$ ($(i,j)\in\mathcal D_e$, $i\neq j$) carries a relation type $r_{ij} \in \mathcal S_r = \{1,\dots,C_r\}$, including no-relation. We group all discrete coordinates $\mathcal D_{\mathrm D}=\mathcal D_n\cup\mathcal D_e$ into $S=((o_i)_{i\in\mathcal D_n},(r_{ij})_{(i,j)\in\mathcal D_e})\in\mathcal X_{\mathrm D}=\mathcal S_o^{|\mathcal D_n|}\times\mathcal S_r^{|\mathcal D_e|}$ and boxes into $\mathbf B=(\mathbf b_i)_{i=1}^{N}\in\mathbb R^{N\times 4}$ to represent a scene graph as $\mathbf T=(S,\mathbf B)\in\mathcal X_{\mathrm D}\times\mathbb R^{N\times 4}$, with $C_o{=}11$ and $C_r{=}6$ on Endoscapes-SG201.

\subsection{Mixed Discrete-Continuous Flow Matching}
Flow matching \citep{lipman2023flow} transports continuous noise to data along a single-time probability path, and discrete flow matching \citep{gat2024discrete} extends this to categorical data via CTMCs. Assigning each modality its own time replaces this path with a probability surface that recovers single-time flows along its diagonal.

\noindent \textbf{Probability surface.}
Let $\mathbf T_1=(S_1,\mathbf B_1)\sim p_{\mathrm{data}}$ be a clean graph. We use a factorized source $p_{\mathrm{noise}}(\mathbf T) = p_{\mathrm{noise}}^{\mathrm C}(\mathbf B)\prod_{d\in\mathcal D_{\mathrm D}} q_0^d(S^d)$, where $p_{\mathrm{noise}}^{\mathrm C}(\mathbf B)=\mathcal N(\mathbf 0,\sigma^2 I)$ is an isotropic Gaussian and each discrete coordinate $d$ is drawn from a known distribution $q_0^d$ on its corruption alphabet $\overline{\mathcal S}_d\supseteq\mathcal S_d$, with $\overline{\mathcal X}_{\mathrm D}=\prod_{d\in\mathcal D_{\mathrm D}}\overline{\mathcal S}_d$.

With two time variables $(t,\tilde t)\in[0,1]^2$ ($t$ for labels, $\tilde t$ for boxes) and linear interpolation $\mathbf B_{\tilde t}=(1-\tilde t)\mathbf B_0+\tilde t\mathbf B_1$, marginalizing factorized conditional paths defines the probability surface
\begin{equation}
  \label{eq:mixed_probability_path}
  p_{t,\tilde t}(S,\mathbf B)
  =
  \mathop{\mathbb E}\limits_{\substack{\mathbf T_1\sim p_{\mathrm{data}}\\\mathbf B_0\sim p_{\mathrm{noise}}^{\mathrm C}}}
  \!\left[
    \delta_{\mathbf B_{\tilde t}}(\mathbf B)
    \,
    \prod_{d\in\mathcal D_{\mathrm D}} p_t^d(S^d\mid S_1^d)
  \right].
\end{equation}

Let $\kappa_t$ be a strictly increasing, continuously differentiable function on $[0,1]$ with $\kappa_0=0$ and $\kappa_1=1$. For a clean graph label $S_1^d$, the chosen conditional path is
\begin{equation}
  \label{eq:disc_conditional_path}
  p_t^d(a\mid S_1^d)=(1-\kappa_t)q_0^d(a)+\kappa_t\delta_{S_1^d}(a),
  \, a\in\overline{\mathcal S}_d.
\end{equation}
The resulting surface satisfies the endpoint conditions $p_{0,0}=p_{\mathrm{noise}}$ and $p_{1,1}=p_{\mathrm{data}}$.

\noindent \textbf{Denoiser-induced dynamics.}
The sampler combines a coordinate-wise CTMC for labels with an ODE for boxes (derived in the supplement), using the clean-label posterior and clean-box posterior mean:
\[
  \begin{aligned}
    p_{1\mid t, \tilde t}^{{\mathrm D},d}(a\mid S, \mathbf B_{\tilde t})
    &= \mathbb P(S_1^d=a \mid S_t=S,\mathbf B_{\tilde t}),\\
    m_{1\mid t, \tilde t}^{\mathrm C}(\mathbf B; S_t)
    &= \mathbb E[\mathbf B_1 \mid \mathbf B_{\tilde t}=\mathbf B, S_t].
  \end{aligned}
\]

The CTMC has rate matrix $R_{t,\tilde t}(s,z;\mathbf B_{\tilde t})$ on $\overline{\mathcal X}_{\mathrm D}$, where $\mathbb P(S_{t+\mathrm{d}t}=z\mid S_t=s,\mathbf B_{\tilde t})=R_{t,\tilde t}(s,z;\mathbf B_{\tilde t})\,\mathrm{d}t+o(\mathrm{d}t)$ for $z\neq s$. Writing $s^{d\leftarrow a}$ for $s$ with coordinate $d\in\mathcal D_{\mathrm D}$ replaced by $a\in\overline{\mathcal S}_d$, define for stochasticity $\eta\ge0$
\begin{equation}
  \label{eq:main_discrete_velocity}
  \begin{aligned}
    u_{t, \tilde t, \eta}^{{\mathrm D},d}(a,s;\mathbf B_{\tilde t})
    &= A_{t, \eta}
    \left[
      p_{1\mid t, \tilde t}^{{\mathrm D},d}(a\mid s, \mathbf B_{\tilde t})
      - \delta_{s^d}(a)
    \right]\\
    &\quad
    +\eta\left[q_0^d(a)-\delta_{s^d}(a)\right],
  \end{aligned}
\end{equation}
where $A_{t, \eta}=(\dot\kappa_t+\eta\kappa_t)/(1-\kappa_t)$.
Single-coordinate jump rates are $R_{t,\tilde t}(s,s^{d\leftarrow a};\mathbf B_{\tilde t}) = u_{t,\tilde t,\eta}^{{\mathrm D},d}(a,s;\mathbf B_{\tilde t})$ for $a\neq s^d$, multi-coordinate transitions have rate $0$, and diagonal entries equal the negative total exit rate to preserve probability mass. Boxes evolve under the ODE $\mathrm{d}\mathbf B/\mathrm{d}\tilde t=v_{t,\tilde t}(\mathbf B;S_t)$ with velocity
\begin{equation}
  \label{eq:main_continuous_velocity}
  v_{t, \tilde t}(\mathbf B; S_t)
  =
  \frac{m_{1\mid t, \tilde t}^{\mathrm C}(\mathbf B; S_t)-\mathbf B}{1-\tilde t},
  \qquad \tilde t<1.
\end{equation}

\begin{figure}[tb]
  \centering
  \includegraphics{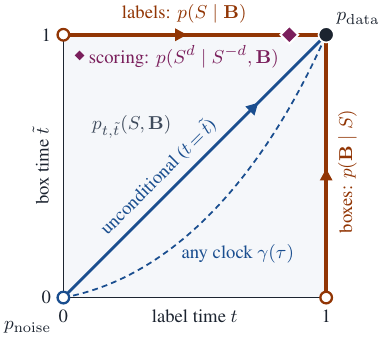}
  \caption{Probability surface of \ours. Interior clocks $\gamma(\tau)$ sample unconditionally, boundary edges sample conditionally, and a top-edge query near $t{=}1$ scores masked labels.}
  \label{fig:prob_square}
\end{figure}

As the following theorem and its corollary show, these dynamics support unconditional sampling along any monotone clock across the unit square (\cref{fig:prob_square}), recovering single-time flow matching \citep{lipman2023flow,gat2024discrete} along the diagonal $t=\tilde t$. Evolving one modality while holding the other clean yields exact population-level conditional sampling in either direction, whereas shared-time formulations do not identify those conditional posteriors.

We define a \emph{clock} as an absolutely continuous, componentwise nondecreasing path $\gamma(\tau)=(t(\tau),\tilde t(\tau))$ with $\gamma(0)=(0,0)$ and $\gamma(1)=(1,1)$.

\begin{theorem}[Clock invariance]
  \label{thm:two_clock_transport}
  Let $\gamma$ be a clock. Started from $(S_0,\mathbf B_0)\sim p_{\mathrm{noise}}$, let the sampler follow the previously described dynamics. This process is well defined and unique in law, its law at time $\tau$ equals $p_{t(\tau),\tilde t(\tau)}$ for every $\tau<1$, and it converges weakly to $p_{\mathrm{data}}$ as $\tau\uparrow1$.
\end{theorem}
In the supplement, we give the formal statement and prove that $p_{t,\tilde t}$ solves a CTMC forward equation in $t$ and a continuity equation in $\tilde t$, whose composition along any clock is well posed under posterior-field regularity.

\begin{corollary}[Exact population-level conditional samplers]
  \label{cor:conditional_boundaries}
  If $p_{\mathrm{data}}(S=s^\star)>0$, fixing $t=1$ and $S=s^\star$, initializing $\mathbf B_0\sim p_{\mathrm{noise}}^{\mathrm C}$, and evolving only the box field samples $p_{\mathrm{data}}(\mathbf B\mid S=s^\star)$. For $p_{\mathrm{data}}(\mathbf B)$-almost every $\mathbf b^\star$, fixing $\tilde t=1$ and $\mathbf B=\mathbf b^\star$, initializing $S_0\sim\prod_dq_0^d$, and evolving only the categorical CTMC samples $p_{\mathrm{data}}(S\mid\mathbf B=\mathbf b^\star)$.
\end{corollary}

\noindent \textbf{Training and sampling.}
The quantities $m_{1\mid t,\tilde t}^{\mathrm C}(\mathbf B; S_t)$ and $p_{1\mid t,\tilde t}^{{\mathrm D},d}(a\mid S_t, \mathbf B)$ are unknown during sampling, so we estimate them with denoising heads $\hat p_\theta^d(a)=p_\theta^d(a\mid \mathbf B_{\tilde t}, S_t, \tilde t, t)$ and $\hat{\mathbf B}_1=m_\theta^{\mathrm C}(\mathbf B_{\tilde t}; S_t, \tilde t, t)$, trained with discrete cross-entropy, box MSE, and auxiliary GIoU:
\[
  \begin{aligned}
    \mathcal{L}(\theta) = \mathbb{E}\Big[
      &-\!\sum_{d \in \mathcal{D}_n}\!\log \hat p_\theta^d(S_1^d)
      - \lambda_e\!\sum_{d \in \mathcal{D}_e}\!\log \hat p_\theta^d(S_1^d) \\
      &+ \lambda_b \|\hat{\mathbf B}_1 - \mathbf B_1\|_2^2
      + \lambda_g\bigl(1 - \operatorname{GIoU}(\hat{\mathbf B}_1, \mathbf B_1)\bigr)
    \Big],
  \end{aligned}
\]
where training samples are drawn as $\mathbf T_1 \sim p_{\mathrm{data}}, \mathbf T_0 \sim p_{\mathrm{noise}}, (t, \tilde{t}) \sim \mathcal T$ (\cref{fig:method_train}). Following \citet{campbell2024generative}, we sample times independently from $\mathcal U(0,1)$ and fix $t=1$ or $\tilde{t}=1$ with probability $0.1$ each so that the model learns how spatial layout and semantic categories constrain each other. These boundary settings are the ones used by the conditional samplers of \cref{cor:conditional_boundaries}, and we ablate this time-sampling schedule against independent and shared-time training in the supplement.

\begin{figure}[tb]
  \centering
  \includegraphics[width=\columnwidth]{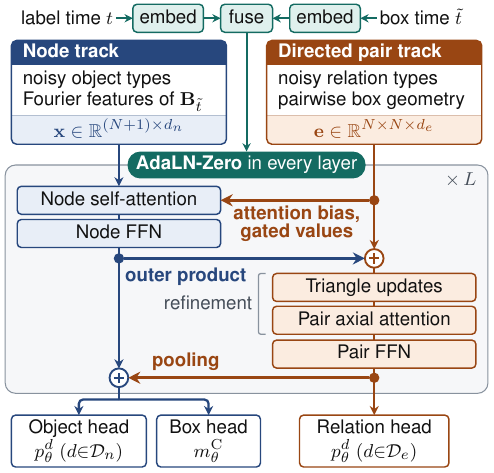}
  \caption{\ours blocks. Node track $\mathbf{x}$ stacks $N$ nodes and the global token (width $d_n$), and pair track $\mathbf{e}$ holds ordered pairs (width $d_e$, diagonal unused).}
  \label{fig:method_block}
\end{figure}

\subsection{Architecture}
We parameterize $p_\theta^d$ and $m_\theta^{\mathrm C}$ across the probability surface with a graph transformer~\citep{ying2021transformers}, the Native Flow Graph Transformer (\cref{fig:method_block}), comprising a node track, a directed pair track for ordered node pairs, and a global scene token.

\noindent \textbf{Cross-modal coupling.}
Both tracks mix semantics and geometry from the input embeddings onward. Each node slot embeds its noisy object type with Fourier features of its noisy box, and each pair slot embeds its noisy relation type with pairwise box geometry (relative offsets, center distance, log-scale ratios, and IoU). We clamp noisy boxes to $[\varepsilon, 1-\varepsilon]$ before computing log-scale ratios and IoU, and clamp predicted boxes before the GIoU loss, so these features and losses remain defined along the Gaussian path. In each block, pair features bias node self-attention logits and gated values, node outer products feed the pair track, triangle multiplicative updates~\citep{jumper2021highly} and pair axial attention refine pairs, and pair-to-node pooling updates nodes. In our coupling ablation (supplement), removing node-to-pair injection (the only path from nodes to pairs) is decisive, while the other directions have two compensating couplings.

\noindent \textbf{Two-time conditioning.}
Separate embeddings of $(t,\tilde t)$ fuse to modulate every layer via AdaLN-Zero~\citep{peebles2023scalable} so one set of weights covers the full probability surface. Together with boundary training times, two-time conditioning lets one network support arbitrary clocks (\cref{thm:two_clock_transport}), conditional sampling (\cref{cor:conditional_boundaries}), and masked scoring (\cref{prop:masked_conditional_recovery}).

\noindent \textbf{Equivariance and heads.}
With no node-order encoding and permutation-equivariant operations throughout, predicted posteriors and scores do not depend on node ordering. Final node features feed object-logit and linear box heads, and pair features feed a relation-logit head, outputting $p_\theta^d$ and $m_\theta^{\mathrm C}$.

\subsection{Graph Scoring}
The masked source uses the augmented corruption alphabets $\overline{\mathcal S}_d=\mathcal S_d\cup\{M\}$ and sets $q_0^d=\delta_M$. At the boundary $\tilde t=1$, the denoising target has an exact interpretation. For a partially masked state $s$, let $U(s)=\{j\in\mathcal D_{\mathrm D}:s^j\neq M\}$ and write $s^{U(s)}$ for the revealed values.

\begin{proposition}
\label{prop:masked_conditional_recovery}
Assume $q_0^d=\delta_M$. For every $t \in (0,1)$, for $p_{\mathrm{data}}$-almost every clean layout $b$, every $s\in\overline{\mathcal X}_{\mathrm D}$ with positive probability, every coordinate $d$, and every clean candidate $a\in\mathcal S_d$, the clean-label posterior obeys
\[
 \begin{aligned}
   &p_{1\mid t,1}^{{\mathrm D},d}
   \left(a\mid S_t=s,\mathbf B_1=b\right)
   = \\
   &\quad
   \begin{cases}
     \delta_{s^d}(a),
     & d\in U(s),\\
     p_{\mathrm{data}}
     \left(S^d=a\mid S^{U(s)}=s^{U(s)},\mathbf B=b\right),
     & d\notin U(s).
   \end{cases}
 \end{aligned}
\]
\end{proposition}

With exactly one masked coordinate $d$, \cref{prop:masked_conditional_recovery} gives $p_{\mathrm{data}}(S^d\mid S^{-d},\mathbf B)$, the conditional of that label given the remaining graph. For a graph $G=(S,\mathbf B)$ with $D$ discrete tokens, write $G_{\setminus d}$ for $G$ with only token $d$ masked, and define the \emph{scene-graph pseudo-log-likelihood}
\begin{equation}
  \label{eq:sg_pll}
  \mathrm{SG\text{-}PLL}(G)
  = \frac{1}{D}\sum_{d=1}^{D}
  \log p_{1\mid t^\star,1}^{{\mathrm D},d}\bigl(S^d\mid G_{\setminus d}\bigr),
\end{equation}
where $t^\star=\kappa^{-1}(1-1/D)$ is the time at which the corruption produces one-mask contexts most frequently. The \emph{scene-graph pseudoperplexity} is $\mathrm{SGP}(G)=\exp(-\mathrm{SG\text{-}PLL}(G))$. By \cref{prop:masked_conditional_recovery}, SG-PLL is the normalized log-pseudo-likelihood \citep{besag1975statistical} of the graph semantics given the layout. The proof and the choice of $t^\star$ are given in the supplement.

\section{Experiments}
\subsection{Experimental Setup}
\noindent \textbf{Dataset and implementation details.}
We train and evaluate on Endoscapes-SG201~\cite{kim2025holistic}, which provides 1{,}933 scene-graph annotations from 201 laparoscopic cholecystectomy videos. The label space comprises 6 instrument categories (Hook, Grasper, Clipper, Bipolar, Irrigator, Scissors), 5 anatomical structures (Gallbladder, Cystic Duct, Cystic Artery, Cystic Plate, Hepatocystic Triangle), and 5 directed surgical action types plus a no-relation class. Each node is annotated with a bounding box. We use the official train/val/test split.
Because \cref{prop:masked_conditional_recovery} requires a masked source, a single masked-source network trained on the full training split generates the synthetic augmentation graphs (\cref{tab:augmentation}), completes labels (\cref{tab:conditional}), and scores VLM predictions (\cref{tab:vlm}) with unchanged weights. We train separate masked-source networks on COCO-stuff for geometry from semantics (\cref{tab:conditional}) and on the reduced training split shared by all detectors for anomaly detection (\cref{tab:anomaly}). For unconditional generation (\cref{tab:generation}), \ours uses the uniform categorical source (compared with masked and marginal sources in the supplement) and samples along the diagonal clock $t=\tilde t$. We choose the number of sampling steps where validity and label fidelity have converged, using $K=256$ Euler steps for the generation benchmark and $K=128$ for conditioning, while scoring requires no sampling. For unconditional sampling, all models draw the node count from the training-set distribution. Complete protocols, hyperparameters, baseline details, and metric definitions are given in the supplement.

\noindent \textbf{Evaluation metrics.}
We report established metrics~\cite{vignac2023digress,qin2024defog}: distributional MMDs (N-MMD, D-MMD, E-MMD), triplet total variation (T-TV), and spatial F1 (F1-V, F1-A, F1-F, F1-BO). Because standard statistics miss strict surgical rules on which instrument--action--anatomy triplets are valid, we add validity and novelty metrics. An edge is \emph{positive} when $r_{ij}$ is not the no-relation label. The valid-triplet support $\mathcal S$ consists of the 28 positive $(o_i, r_{ij}, o_j)$ triplet types in the expert annotations and contains no frame, box, or frequency information. \emph{AllValid} is the fraction of generated graphs with at least one positive edge and every positive triplet in $\mathcal S$, so empty graphs do not count as valid by default. Repeating training graphs can inflate AllValid, so we pair it with two novelty metrics defined up to label-preserving isomorphism. Let $\mathcal D$ and $\mathcal D_{\mathrm{train}}$ be the dataset and training graphs, so $\mathcal H = \mathcal D \setminus \mathcal D_{\mathrm{train}}$ contains the real structures unseen in training. \emph{Discovery} is the number of generated graphs per 1{,}000 that lie in $\mathcal H$, and \emph{NVP} (novel-valid precision) is the fraction of AllValid graphs outside $\mathcal D_{\mathrm{train}}$ that lie in $\mathcal H$. Neither metric rewards repeating training graphs or randomly assembling triplets from $\mathcal S$, so both capture compositional validity beyond isolated triplets. Since $\mathcal H$ is a finite sample of valid surgical scenes, both are lower bounds on the rate of realistic novel generation. All three validity and novelty metrics evaluate generated graphs against expert ground truth.
\begin{table*}[t]
  \centering
  \small
  \begin{tabular}{@{}l*{11}{@{\hspace{8pt}}c}@{}}
    \toprule
    Method & N-MMD$\downarrow$ & F1-V$\uparrow$ & F1-A$\uparrow$ & F1-F$\uparrow$ & F1-BO$\uparrow$ & D-MMD$\downarrow$ & E-MMD$\downarrow$ & T-TV$\downarrow$ & AllValid$\uparrow$ & Discovery$\uparrow$ & NVP$\uparrow$ \\
    \midrule
    DiffuseSG & \textit{0.0021} & 0.2767 & 0.4546 & 0.2990 & 0.2711 & \textbf{0.0002} & 0.0156 & \textit{0.1878} & \textbf{0.8965} & 6.8 & \textit{0.0910} \\
    DeFoG & 0.0096 & \textit{0.3065} & 0.4749 & \textit{0.3283} & \textit{0.2964} & 0.0060 & \textit{0.0100} & 0.3995 & 0.5547 & \textit{17.6} & 0.0424 \\
    D3PM & 0.0179 & 0.2794 & 0.4084 & 0.3010 & 0.2774 & 0.5689 & 0.1290 & 0.9598 & 0.0000 & 0.0 & 0.0000 \\
    DiGress & 0.0029 & 0.3047 & \textit{0.5070} & 0.3282 & 0.2945 & 0.0027 & 0.0373 & 0.2655 & 0.8428 & \textit{17.6} & 0.0476 \\
    \ours & \textbf{0.0015} & \textbf{0.3867} & \textbf{0.5904} & \textbf{0.4181} & \textbf{0.3222} & \textit{0.0011} & \textbf{0.0019} & \textbf{0.1554} & \textit{0.8525} & \textbf{26.4} & \textbf{0.2081} \\
    \bottomrule
  \end{tabular}
  \caption{Unconditional generation on Endoscapes-SG201: distributional metrics, spatial F1, and the validity and novelty metrics. Best value per column in bold, second best in italics.}
  \label{tab:generation}
\end{table*}

\begin{figure}[tb]
  \centering
  \small
  \begin{tabular}{@{}c*{4}{@{\hspace{3pt}}c}@{}}
    \rotatebox[origin=c]{90}{Scene graph} & \raisebox{-.5\height}{\includegraphics[width=0.22\linewidth]{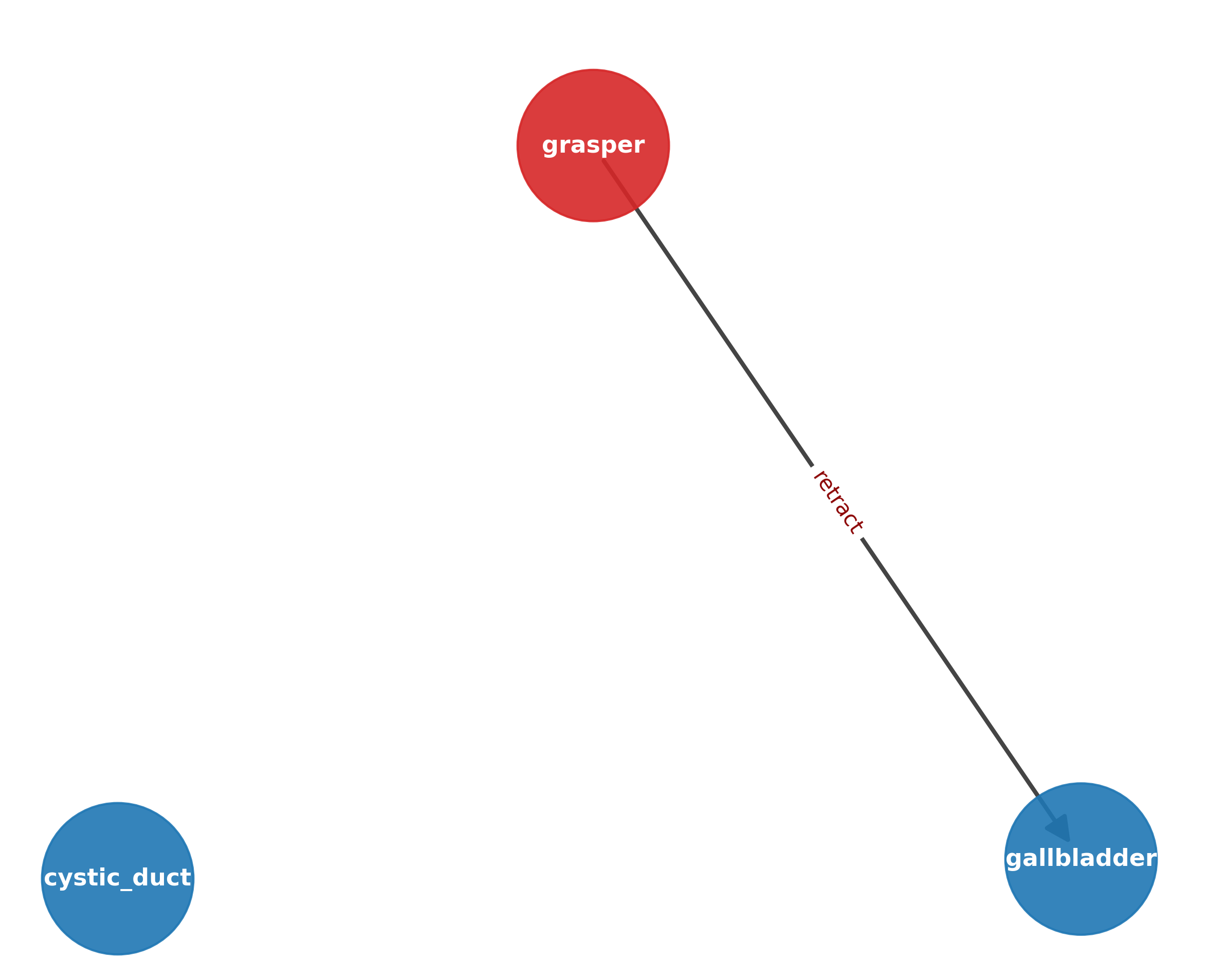}} & \raisebox{-.5\height}{\includegraphics[width=0.22\linewidth]{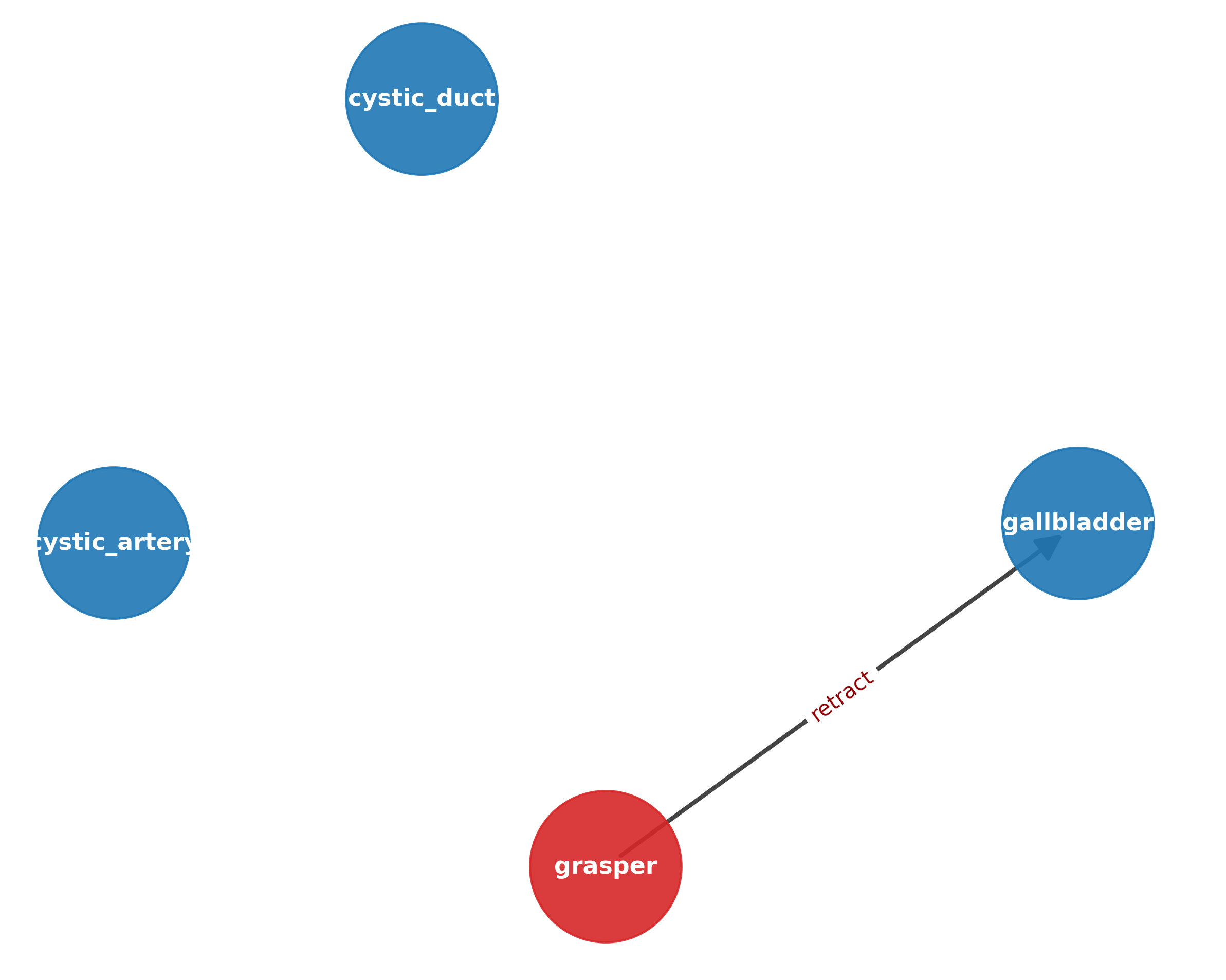}} & \raisebox{-.5\height}{\includegraphics[width=0.22\linewidth]{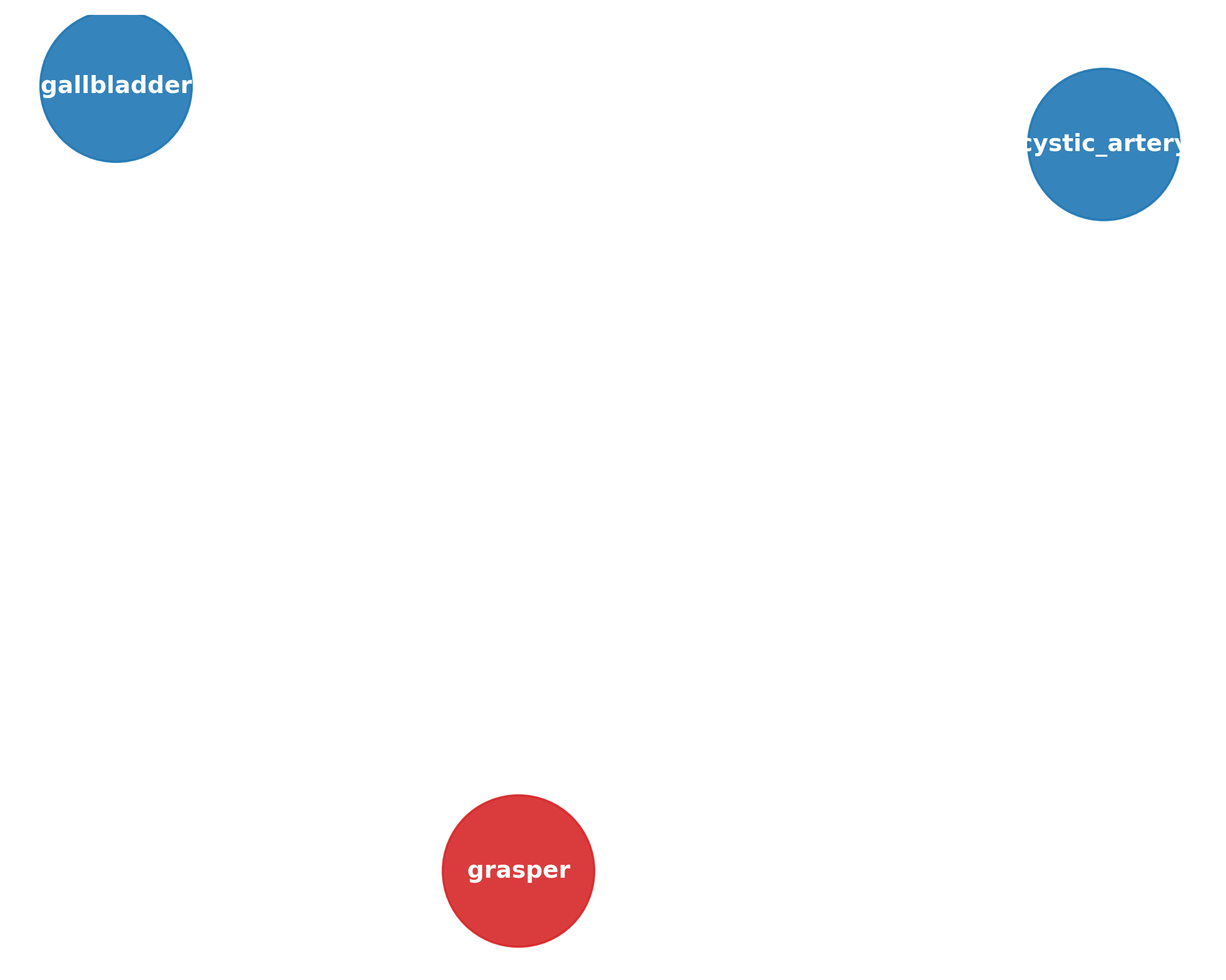}} & \raisebox{-.5\height}{\includegraphics[width=0.22\linewidth]{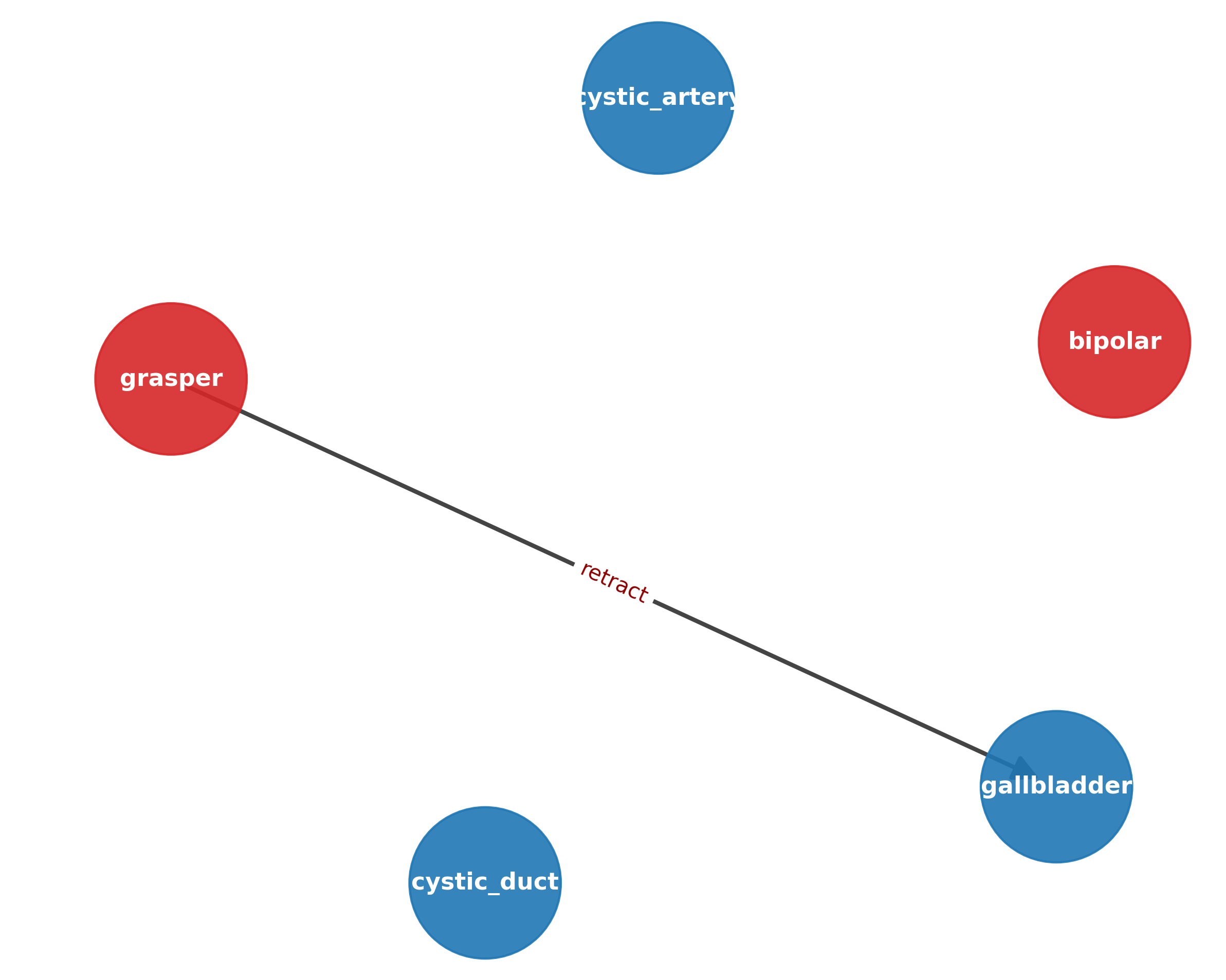}} \\
    \rotatebox[origin=c]{90}{Layout} & \raisebox{-.5\height}{\includegraphics[width=0.22\linewidth]{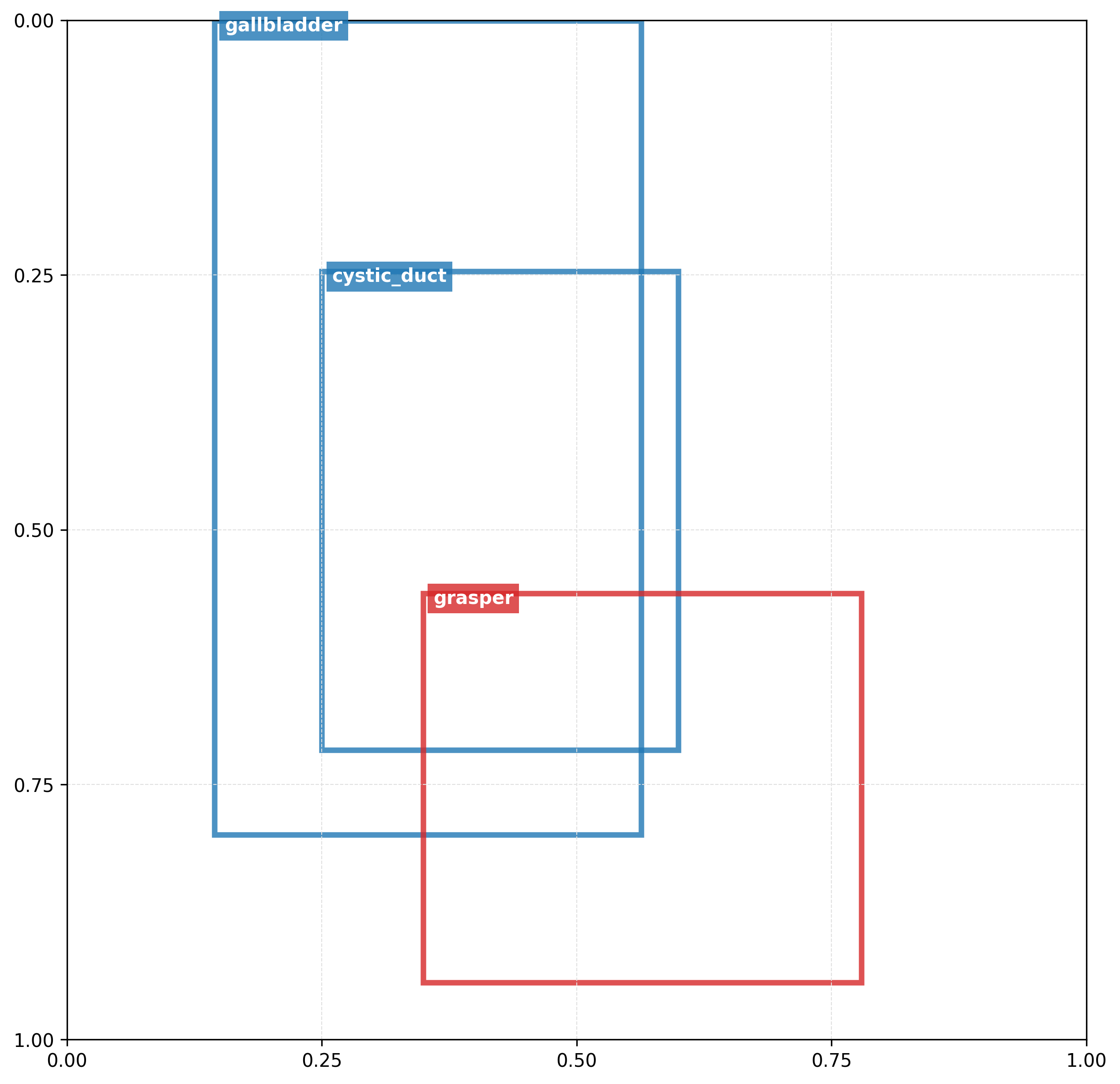}} & \raisebox{-.5\height}{\includegraphics[width=0.22\linewidth]{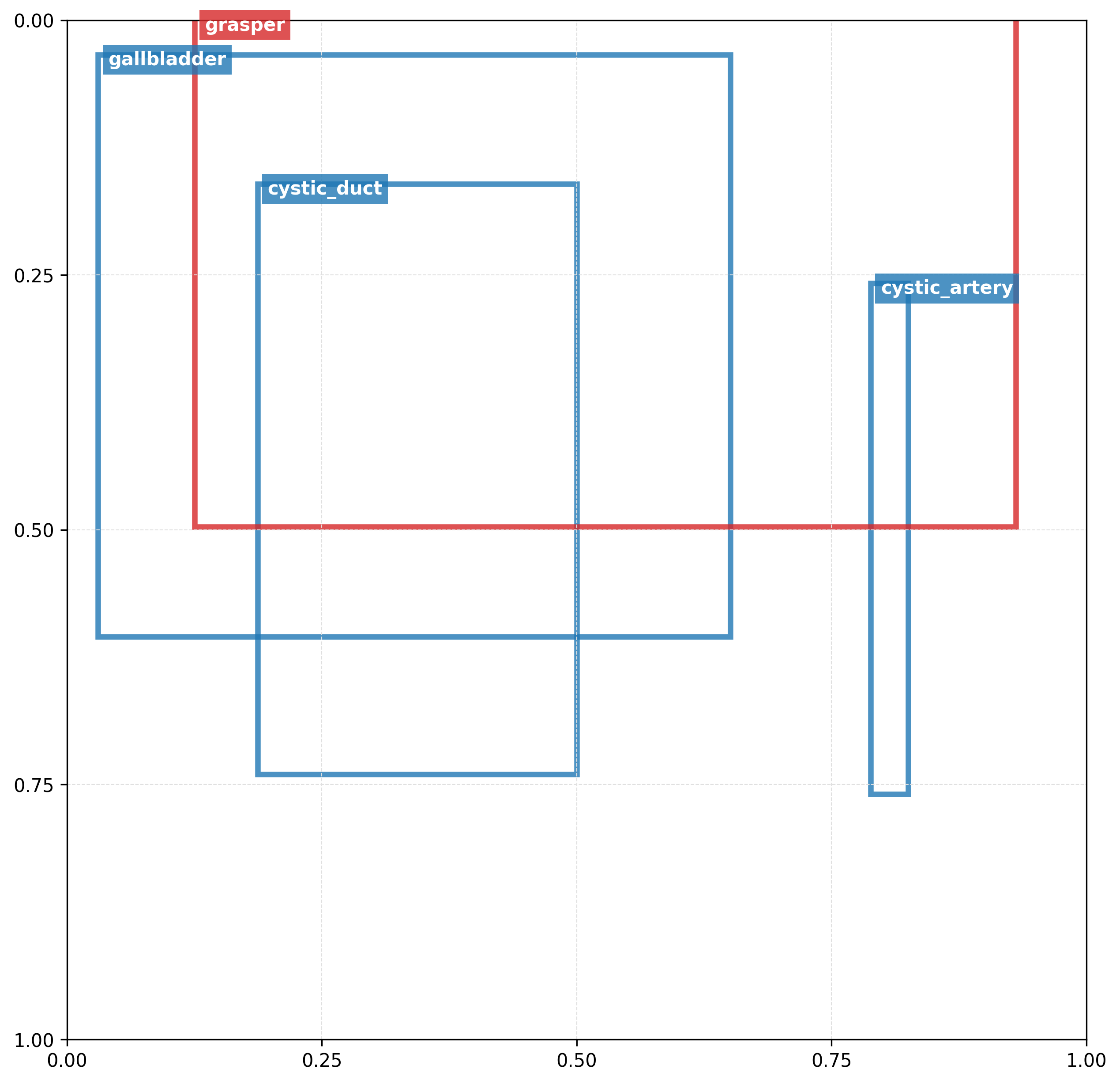}} & \raisebox{-.5\height}{\includegraphics[width=0.22\linewidth]{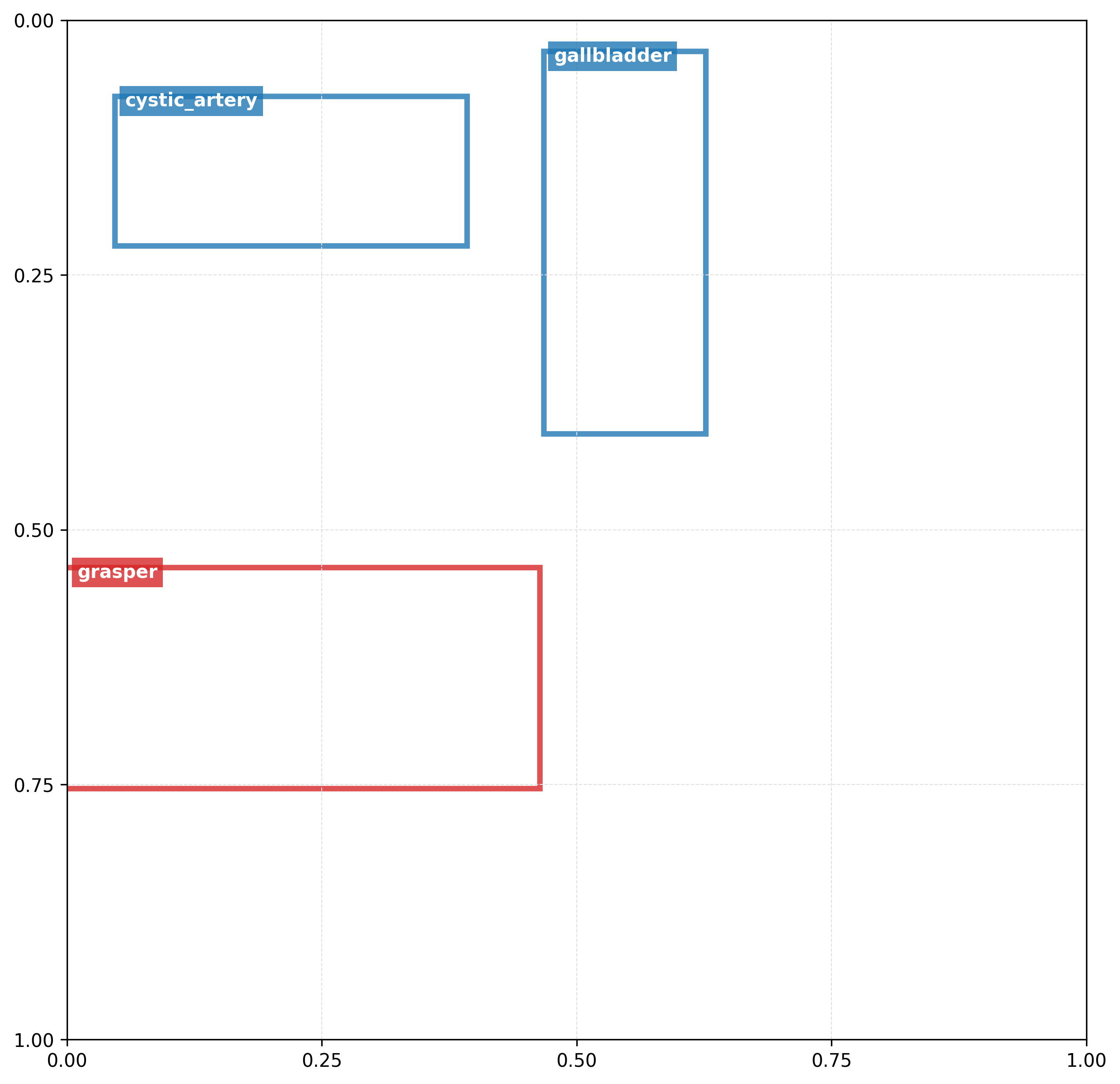}} & \raisebox{-.5\height}{\includegraphics[width=0.22\linewidth]{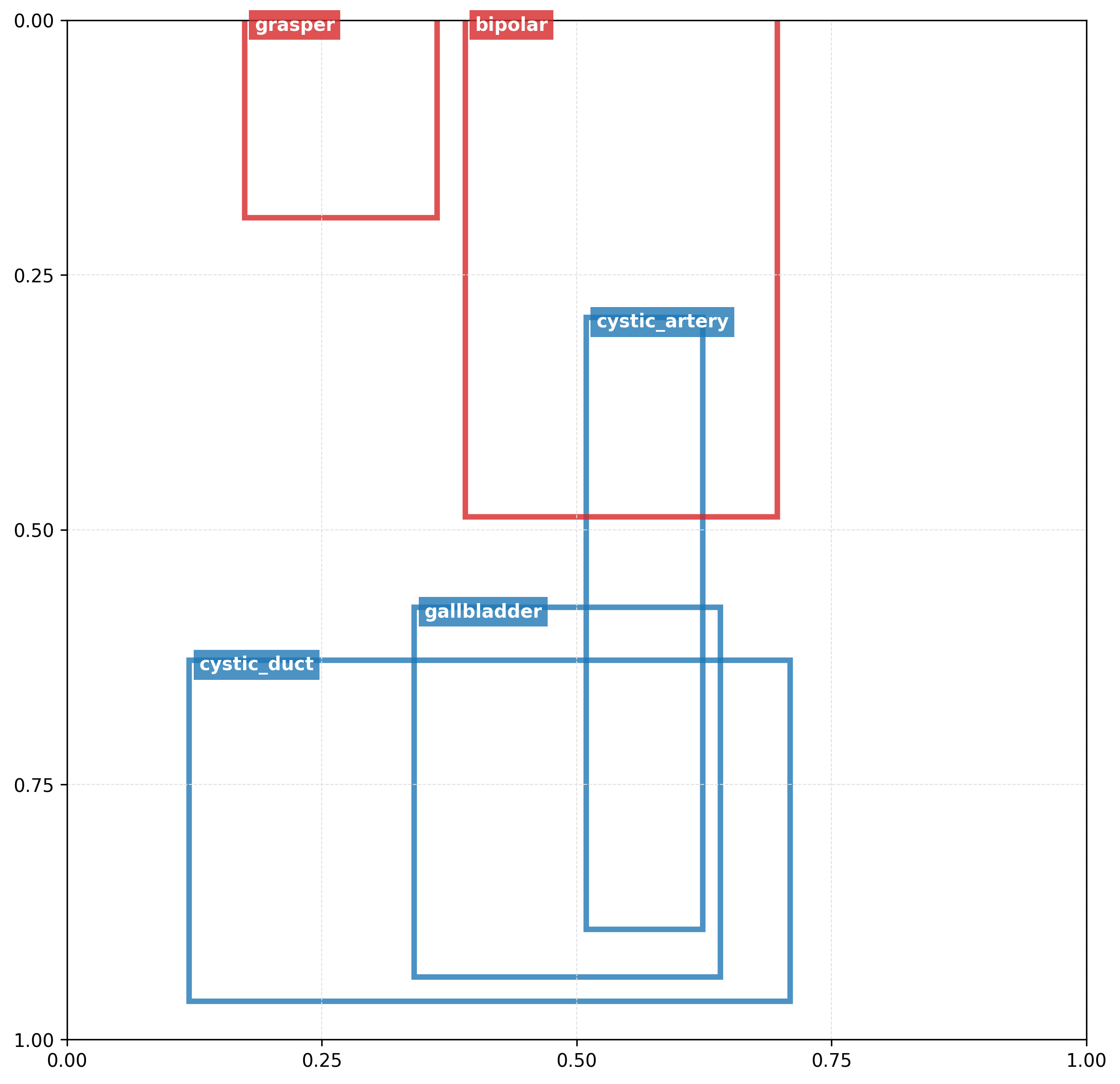}} \\
    \rotatebox[origin=c]{90}{Image} & \raisebox{-.5\height}{\includegraphics[width=0.22\linewidth]{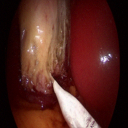}} & \raisebox{-.5\height}{\includegraphics[width=0.22\linewidth]{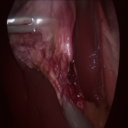}} & \raisebox{-.5\height}{\includegraphics[width=0.22\linewidth]{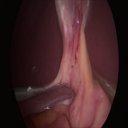}} & \raisebox{-.5\height}{\includegraphics[width=0.22\linewidth]{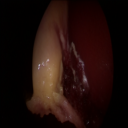}} \\
  \end{tabular}
  \caption{Unconditional samples from \ours: generated scene graphs, their layouts, and endoscopic frames synthesized from the layouts.}
  \label{fig:qualitative}
\end{figure}

\subsection{Results}
\noindent \textbf{Synthetic data augmentation.}
A learned scene prior can serve as a data source, since scene-graph annotation is labor-intensive~\cite{nwoye2023cholectriplet} and the rarest actions receive the least supervision. We test validity and novelty functionally on downstream relation prediction, where a relation head classifies every ordered node pair into the six relation labels given node classes and boxes. Graphs with triplets outside $\mathcal S$ are discarded, and a stricter variant removes every candidate isomorphic to a real training graph so gains cannot come from replaying training structures. From each generator's candidates, the same predicate-stratified selector composes a 1{,}186-graph dose matching the real training size while rebalancing the five actions. Because the real training split holds only 202 rare-action edges, rebalancing or oversampling real data can only repeat them, whereas a learned prior supplies novel ones. For masked-source \ours, we pool candidates across three $\eta$ settings. We train the relation head on real graphs alone, real plus one dose, or one dose alone to test whether synthetic graphs can substitute for real ones. We compare against DeFoG, DiGress, and DiffuseSG (D3PM yields too few valid candidates to fill a dose) and report positive macro-F1, rare-action F1 over the three rarest training predicates, and edge AUROC.
\begin{table}[t]
  \centering
  \small
  \begin{tabular}{@{}l*{3}{@{\hspace{3pt}}c}@{}}
    \toprule
    Training data & Macro-F1$\uparrow$ & Rare-F1$\uparrow$ & AUROC$\uparrow$ \\
    \midrule
    Real only & 0.435 $\pm$ 0.010 & 0.241 $\pm$ 0.006 & 0.9925 $\pm$ 0.0004 \\
    \midrule
    Real + \ours & \textit{0.490 $\pm$ 0.027} & 0.334 $\pm$ 0.038 & \textbf{0.9927 $\pm$ 0.0004} \\
    Real + DeFoG & 0.422 $\pm$ 0.010 & 0.234 $\pm$ 0.003 & \textit{0.9920 $\pm$ 0.0007} \\
    Real + DiGress & 0.445 $\pm$ 0.027 & 0.269 $\pm$ 0.043 & 0.9917 $\pm$ 0.0004 \\
    Real + DiffuseSG & 0.484 $\pm$ 0.030 & 0.322 $\pm$ 0.050 & 0.9919 $\pm$ 0.0006 \\
    \midrule
    \ours only & \textbf{0.509 $\pm$ 0.018} & \textbf{0.371 $\pm$ 0.017} & 0.9918 $\pm$ 0.0004 \\
    DeFoG only & 0.357 $\pm$ 0.028 & 0.223 $\pm$ 0.010 & 0.9876 $\pm$ 0.0012 \\
    DiGress only & 0.442 $\pm$ 0.026 & 0.317 $\pm$ 0.025 & 0.9885 $\pm$ 0.0005 \\
    DiffuseSG only & 0.484 $\pm$ 0.040 & \textit{0.362 $\pm$ 0.064} & 0.9881 $\pm$ 0.0005 \\
    \bottomrule
  \end{tabular}
  \caption{Downstream relation prediction: macro-F1, rare-action F1, and edge AUROC as mean $\pm$ standard deviation over 15 seeds. Best value per column among rows using synthetic graphs in bold, second best in italics. The stricter variant is reported in the supplement.}
  \label{tab:augmentation}
\end{table}

\noindent \textbf{Cross-modal conditional generation.}
By \cref{cor:conditional_boundaries}, each boundary edge of the $(t,\tilde t)$ square defines an exact population-level conditional sampler with no retraining or added parameters. \emph{Semantics from geometry} (clock $s\mapsto(s,1)$) fixes the boxes of each Endoscapes test graph and generates all node and pair labels, testing how spatial configuration determines surgical semantics. We report node accuracy, positive-predicate recall, pair accuracy, and false-positive rate against a majority-class baseline and a class-pair frequency oracle given ground-truth classes. \emph{Geometry from semantics} (clock $s\mapsto(1,s)$) generates all boxes from graph labels. Because surgical action predicates do not determine geometry, we evaluate this direction on COCO-stuff~\cite{caesar2018coco}, which has geometric predicates. The same setup scales to 113{,}259 training graphs, 171 classes, and 32-node graphs. We measure predicate recovery under a reconstructed sg2im rule against the ground-truth box ceiling and a relation-blind class-marginal baseline.
\begin{table}[t]
  \centering
  \small
  \begin{tabular}{@{}l*{4}{@{\hspace{5.5pt}}c}@{}}
    \toprule
    Semantics from geometry & Node$\uparrow$ & Pred.\ rec.$\uparrow$ & Pair$\uparrow$ & FPR$\downarrow$ \\
    \midrule
    \ours, boxes only & 0.735 & 0.636 & 0.958 & 0.021 \\
    Majority class & 0.192 & -- & -- & -- \\
    Pair-freq. GT classes & -- & 0.644 & 0.974 & 0.004 \\
    \midrule
    Geometry from semantics & Sat.$\uparrow$ & Ab./Bel.$\uparrow$ & L./R.$\uparrow$ & In./Sur.$\uparrow$ \\
    \midrule
    \ours, labels only & 0.871 & 0.890 & 0.839 & 0.911 \\
    Ground-truth boxes & 0.891 & 0.896 & 0.860 & 0.999 \\
    Class-marginal boxes & 0.300 & 0.415 & 0.205 & 0.140 \\
    \bottomrule
  \end{tabular}
  \caption{Cross-modal conditional generation: all labels from boxes on Endoscapes-SG201 (top) and all boxes from labels on COCO-stuff (bottom), with satisfaction overall and per predicate group (above/below, left/right, inside/surrounding).}
  \label{tab:conditional}
\end{table}

\noindent \textbf{Anomaly detection.}
A learned scene prior can be queried as a runtime safety monitor when perception errors (misclassified nodes, mislabeled interactions, or hallucinated edges) risk propagating to downstream decision support. Such a monitor must catch locally plausible errors such as anatomical misidentification~\cite{way2003causes}, whose triplets are individually valid yet compositionally wrong, without flagging valid structures absent from training. Matching those three error modes, we corrupt each test graph by node relabeling, relation relabeling, or edge insertion while constraining every affected positive triplet to $\mathcal S$, so they pass triplet-level checks and detecting them requires compositional context. All detectors are trained on a reduced split excluding graphs with any of three held-out triplets, and test graphs carrying a held-out triplet serve as \emph{hard negatives}. Masked-source \ours scores each token by its negative log-probability conditioned on the rest of the graph (\cref{eq:sg_pll}, \cref{prop:masked_conditional_recovery}). We compare against frequency heuristics (triplet lookup, co-action rarity), a Weisfeiler--Lehman $k$-NN detector (WL-kNN)~\cite{shervashidze2011weisfeiler}, OCGIN, and the native loss features of D3PM, DiGress, DeFoG, and DiffuseSG, mapping each method's features through the same kernel-density likelihood-ratio adapter fitted on validation data. We report per-edit AUROC in the \emph{detection} regime (all 289 clean test graphs as negatives) and the \emph{hard-negative} regime (only the 65 hard negatives), which tests whether a detector separates corrupted scenes from valid-but-unseen ones.
\begin{table}[t]
  \centering
  \small
  \begin{tabular}{@{}l*{8}{@{\hspace{3pt}}c}@{}}
    \toprule
    & \multicolumn{4}{c}{Detection AUROC$\uparrow$} & \multicolumn{4}{c}{Hard-negative AUROC$\uparrow$} \\
    \cmidrule(lr){2-5}\cmidrule(l){6-9}
    Method & Node & Rel. & Edge & Macro & Node & Rel. & Edge & Macro \\
    \midrule
    \ours & \textbf{0.960} & \textbf{0.957} & \textbf{0.941} & \textbf{0.953} & \textbf{0.919} & \textbf{0.911} & \textbf{0.883} & \textbf{0.904} \\
    Lookup & 0.626 & 0.876 & 0.912 & 0.805 & 0.334 & 0.675 & 0.842 & 0.617 \\
    Co-action & 0.570 & 0.442 & 0.441 & 0.484 & 0.716 & 0.603 & 0.612 & 0.644 \\
    WL-kNN & \textit{0.857} & \textit{0.933} & \textit{0.939} & \textit{0.909} & 0.725 & \textit{0.877} & \textit{0.882} & \textit{0.828} \\
    OCGIN & 0.697 & 0.671 & 0.564 & 0.644 & 0.605 & 0.560 & 0.447 & 0.537 \\
    D3PM & 0.807 & 0.505 & 0.509 & 0.607 & \textit{0.851} & 0.568 & 0.567 & 0.662 \\
    DiGress & 0.732 & 0.803 & 0.840 & 0.792 & 0.724 & 0.828 & 0.867 & 0.807 \\
    DeFoG & 0.785 & 0.745 & 0.757 & 0.762 & 0.823 & 0.817 & 0.822 & 0.821 \\
    DiffuseSG & 0.661 & 0.765 & 0.796 & 0.741 & 0.588 & 0.702 & 0.743 & 0.678 \\
    \bottomrule
  \end{tabular}
  \caption{Anomaly detection AUROC per corruption type and macro average in both regimes (DeLong 95\% CIs in the supplement). Best value per column in bold, second best in italics.}
  \label{tab:anomaly}
\end{table}

\noindent \textbf{Reference-free VLM evaluation.}
The corruptions above are synthetic proxies for perception errors, so we also score real perception outputs. VLMs are increasingly applied to surgical scene understanding~\cite{zeng2025surgvlm}, yet evaluating their predictions requires expert references rarely available for new procedures or institutions. We prompt four VLMs (Gemini 3 Flash Preview, GPT-5 Mini, Kimi K2.5, Qwen 3.5) to predict a scene graph (node classes, boxes, directed relations) for each test image. The Endoscapes masked-source network from \cref{tab:augmentation,tab:conditional} scores each prediction with its scene-graph pseudoperplexity (\cref{eq:sg_pll}) given the predicted boxes, averaging the same per-token conditionals over the whole graph because the target is overall plausibility instead of a single corrupted token. Mean pseudoperplexity ranks VLMs without references, and the node and edge terms of SG-PLL separate entity recognition from relational reasoning. We score ground-truth test graphs identically as an anchor.
\begin{table}[t]
  \centering
  \small
  \begin{tabular}{@{}l*{4}{@{\hspace{4.5pt}}c}@{}}
    \toprule
    Source & SGP$\downarrow$ & SG-PLL$\uparrow$ & Node$\uparrow$ & Edge$\uparrow$ \\
    \midrule
    Gemini 3 Flash Preview & \textbf{10.171} & $\mathbf{-1.259}$ & $-3.230$ & $\mathbf{-0.657}$ \\
    GPT-5 Mini & \textit{26.568} & $\mathit{-1.940}$ & $-4.359$ & $\mathit{-1.038}$ \\
    Kimi K2.5 & 90.236 & $-2.052$ & $\mathbf{-2.722}$ & $-1.854$ \\
    Qwen 3.5 & 3190.882 & $-2.094$ & $\mathit{-3.062}$ & $-1.789$ \\
    \midrule
    Ground truth (test) & 1.486 & $-0.201$ & $-0.518$ & $-0.118$ \\
    \bottomrule
  \end{tabular}
  \caption{Reference-free VLM evaluation on Endoscapes-SG201 test images: mean scene-graph pseudoperplexity (SGP), mean SG-PLL, and its node and edge components. Best value among VLMs in bold, second best in italics.}
  \label{tab:vlm}
\end{table}

\noindent \textbf{Findings.}
In unconditional generation (\cref{tab:generation}), \ours attains the best value on nine of eleven metrics and is second on D-MMD and AllValid (both led by DiffuseSG). The largest margins are on spatial F1, E-MMD, and NVP, while N-MMD and T-TV are closer to DiffuseSG. DiffuseSG's AllValid lead comes with low novelty (Discovery 6.8, NVP 0.0910), because most of its valid graphs are isomorphic to training graphs and thus reflect memorization. On the same metrics, D3PM produces no valid graphs (AllValid 0.0000) and DeFoG generates novel structures that are rarely valid (Discovery 17.6, NVP 0.0424). \Cref{fig:qualitative} illustrates unconditional samples whose layouts condition a separately trained diffusion model to synthesize endoscopic frames under the joint factorization $p(\mathcal S)p(\mathcal I\mid\mathcal S)$. The downstream tasks below test how these generation differences affect utility.

In augmentation (\cref{tab:augmentation}), an equal-size \ours dose outperforms the real training graphs it replaces (macro-F1 0.509 vs.\ 0.435, rare-action F1 0.371 vs.\ 0.241) and still does with every training-isomorphic graph removed (0.478 and 0.357), so the gains do not come from reproducing the training set. They concentrate on rare actions, since the selector can rebalance actions only when the generator supplies valid novel rare-action graphs. DeFoG's largely invalid pool degrades the predictor (0.357) and D3PM cannot fill a dose, while for \ours, re-adding real data reintroduces imbalance so Real + \ours trails \ours only on F1. Edge AUROC stays at its ${\sim}0.99$ ceiling in all conditions.

In conditional sampling (\cref{tab:conditional}), spatial layout strongly constrains surgical semantics. From boxes alone, \ours recovers 73.5\% of node classes and nearly matches a frequency oracle given ground-truth classes on predicate recall (0.636 vs.\ 0.644). In the reverse direction, layouts generated from labels satisfy 87.1\% of conditioned geometric constraints (97.7\% of the metric's own ceiling), versus 30.0\% for relation-blind class-marginal boxes, so the model captures how labels and relations condition box placement.

As a monitor (\cref{tab:anomaly}), \ours has the highest AUROC in all eight columns and reaches at least 0.883, matching WL-kNN on edge insertion while leading every baseline on macro AUROC in both regimes (paired DeLong $p < 0.005$). The hard-negative split separates rule learning from memorization. Triplet lookup ranks valid-but-unseen graphs as more anomalous than node corruptions (0.334), global-loss scoring on generative baselines conflates rare scenes with invalid ones (hard-negative macro AUROC at most 0.821), and WL-kNN trails by 0.044 and 0.076 in macro AUROC. Leave-one-out scoring (\cref{prop:masked_conditional_recovery}) instead checks whether context explains each token and reaches 0.904 macro AUROC on valid-but-unseen scenes.

In reference-free VLM evaluation (\cref{tab:vlm}), ground-truth graphs achieve far lower pseudoperplexity than every VLM (1.486 vs.\ 10.171 for the best VLM). Splitting SG-PLL into node and edge terms separates error sources, as Kimi K2.5 and Qwen 3.5 rank highest on nodes yet score poorly on edges.

Across all five tasks, \ours operates via inference-time choices on the $(t,\tilde t)$ square, and one masked-source network handles generation, label completion, and scoring with unchanged weights. Discovery of unseen structures, synthetic-only training gains, and hard-negative anomaly AUROC all confirm that \ours generalizes beyond the training set.

\section{Conclusion}
We introduced unconditional surgical scene graph generation and \ours, a coupled discrete-continuous flow matching model that gives semantics and geometry independent noising times. On the resulting two-time probability surface, transport holds along any monotone clock; boundary clocks provide exact population-level conditioning in both directions; and a single unconditionally trained masked-source network generates scenes, completes labels, and scores graphs without retraining. \ours achieved the best value on nine of eleven generation metrics with the highest rate of novel valid structures, whereas baselines that relax categories or omit geometry lose spatial fidelity, validity, or novelty. Compact vocabularies and strict compositional rules make structured generation viable, while evaluation must separate rule learning from memorization. The current prior models single frames with box-level geometry. Extending it over time and to other mixed discrete-continuous domains remains future work.

\section*{Acknowledgments}
This work is a collaboration between ELLIS Institute Finland and ELLIS Unit Munich. The work was done when Pietro Palombini was an intern at TUM, funded through the UEAwards program.

\renewcommand{\bibfont}{\small}
\bibliography{ref}

\end{document}


\maketitle

\appendix
\section*{Appendix Overview}

\paragraph{Qualitative examples (\cref{sec:supp_qualitative}).}
Generated scene graphs and layouts, selected to follow the operative sequence of a laparoscopic cholecystectomy.

\paragraph{Ablations and inference-time analysis (\cref{sec:supp_extended_ablations,sec:supp_eta,sec:supp_sampling_steps}).}
The categorical source distribution and the architecture couplings, the stochasticity parameter $\eta$, and the number of sampling steps, all evaluated on the unconditional generation metrics.

\paragraph{Frequency statistics (\cref{sec:supp_frequency_stats}).}
Relative instrument and action frequencies across the dataset splits and the generated samples.

\paragraph{Additional datasets (\cref{sec:supp_additional_datasets}).}
Unconditional generation on COCO-stuff, Visual Genome, and CAT-SG.

\paragraph{Theory (\cref{sec:supp_flow_matching_derivations,sec:supp_two_clock_theory,sec:supp_masked_conditionals}).}
The CTMC and ODE dynamics on the probability surface; the precise statement and proof of the clock-invariance theorem and of the exact conditional boundary samplers; the masked-source full conditionals, the graph pseudolikelihood, and the choice of the query time $t^\star$.

\paragraph{Evaluation protocol (\cref{sec:supp_metrics,sec:supp_baseline_adaptations}).}
Formal definitions of the generation metrics and the adaptations of the baselines to Endoscapes-SG201.

\paragraph{Experiment protocols (\cref{sec:supp_downstream_relation_prediction,sec:supp_conditional,sec:supp_anomaly,sec:sgp}).}
Complete protocols of the synthetic data augmentation experiment, including the stricter-variant results, the cross-modal conditional generation experiments, the anomaly detection experiment, and the reference-free VLM evaluation.

\paragraph{Reproducibility and architecture (\cref{sec:supp_reproducibility,sec:supp_architecture}).}
Software and hardware environment, model configurations, hyperparameter optimization, and per-block equations of the Native Flow Graph Transformer.

\section{Qualitative Examples}
\label{sec:supp_qualitative}

\begin{figure*}[p]
  \centering
  \includegraphics[width=\textwidth]{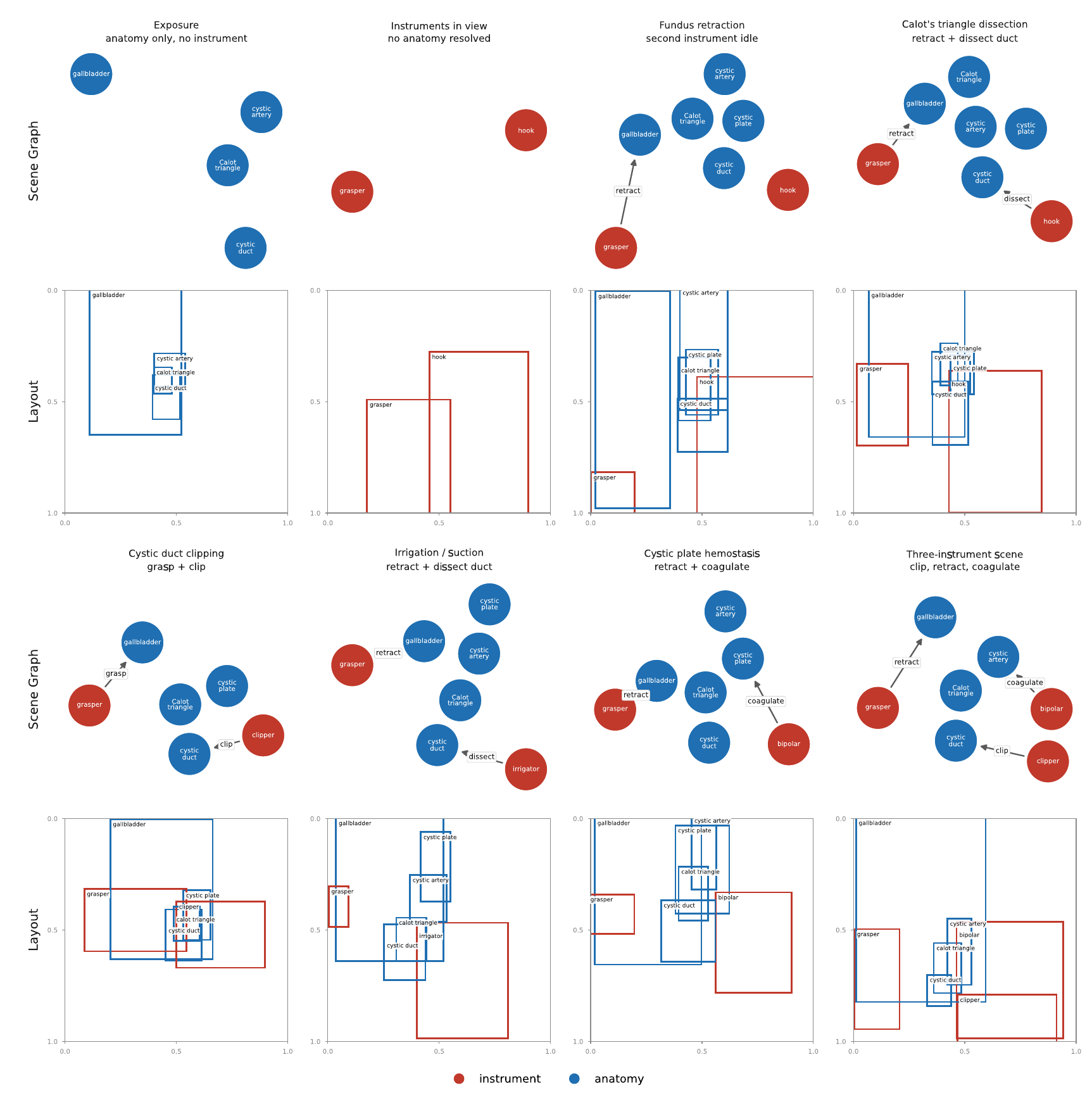}
  \caption{Eight generated scene graphs, selected to follow the operative sequence of a laparoscopic cholecystectomy. For each sample, the scene graph (instrument nodes in red, anatomy in blue, labeled directed edges) is shown above its bounding-box layout in the unit image.}
  \label{fig:supp_qualitative}
\end{figure*}

\Cref{fig:supp_qualitative} shows eight generated scene graphs with their layouts, selected to follow the operative sequence of a laparoscopic cholecystectomy: initial exposure, instruments entering the field, fundus retraction, dissection of the Calot triangle, cystic duct clipping, irrigation, hemostasis of the cystic plate, and a three-instrument scene. Together the panels cover all five action predicates, all five anatomical structures, five of the six instruments, and graphs with zero interacting pairs (in an anatomy-only and an instrument-only scene), one, two, and three.

Every action pairs an instrument with a clinically appropriate target: the grasper retracts or grasps the gallbladder, the hook and the irrigator dissect the cystic duct, the clipper clips it, and the bipolar coagulates the cystic plate and the cystic artery. The fundus-retraction panel contains a hook without any edge, so instruments can be present in a generated scene without acting. The layouts reproduce the geometry of the endoscopic view: the gallbladder occupies a large box reaching the upper image border, the remaining anatomical structures form small, strongly overlapping boxes clustered at its lower edge, and instruments extend into the scene from the image periphery, the retracting grasper from the left and the working instruments from the right or from below.

\section{Ablations}
\label{sec:supp_extended_ablations}

This section ablates the categorical source distribution and the cross-modal couplings of the architecture.

\subsection{Categorical source distribution}

We ablate the categorical source distribution $q_0^d$, training one model each with the uniform, masked, and marginal sources and evaluating the unconditional generation metrics (\cref{sec:supp_metrics}); uniform is the configuration of the generation benchmark. \Cref{tab:supp_source_ablation} reports the results.

Uniform attains the best value on eight of the eleven metrics: the distributional metrics N-MMD, E-MMD, and T-TV, all four spatial F1 metrics, and NVP. Masked and marginal concentrate more of their samples on valid compositions, with AllValid 0.8826 and 0.8811 against 0.8525, and marginal reproduces the degree distribution almost exactly (D-MMD 0.0001); the trade is lower triplet fidelity (T-TV 0.1792 and 0.1753), and masked additionally has the weakest spatial F1 and novelty (Discovery 20.4, NVP 0.1814). Uniform's lead on fidelity and novelty at a modest validity cost makes it the default for generation; the masked source is the one that supports the masked scoring of the anomaly detection and VLM evaluation experiments (\cref{sec:supp_anomaly,sec:sgp}).

\begin{table*}[t]
  \centering
  \small
  \setlength{\tabcolsep}{4pt}
  \begin{tabular}{lccccccccccc}
    \toprule
    Source & N-MMD$\downarrow$ & F1-V$\uparrow$ & F1-A$\uparrow$ & F1-F$\uparrow$ & F1-BO$\uparrow$ & D-MMD$\downarrow$ & E-MMD$\downarrow$ & T-TV$\downarrow$ & AllValid$\uparrow$ & Discovery$\uparrow$ & NVP$\uparrow$ \\
    \midrule
    Uniform & \textbf{0.0015} & \textbf{0.3867} & \textbf{0.5904} & \textbf{0.4181} & \textbf{0.3222} & 0.0011 & \textbf{0.0019} & \textbf{0.1554} & 0.8525 & \textbf{26.4} & \textbf{0.2081} \\
    Masked & 0.0023 & 0.3539 & 0.5467 & 0.3834 & 0.2930 & 0.0004 & 0.0030 & 0.1792 & \textbf{0.8826} & 20.4 & 0.1814 \\
    Marginal & 0.0035 & 0.3862 & 0.5702 & 0.4123 & 0.3151 & \textbf{0.0001} & 0.0030 & 0.1753 & 0.8811 & \textbf{26.4} & 0.1945 \\
    \bottomrule
  \end{tabular}
  \caption{Effect of the categorical source distribution on the unconditional generation metrics; uniform is the configuration of the generation benchmark. Best value per column in bold.}
  \label{tab:supp_source_ablation}
\end{table*}

\subsection{Architecture couplings}

We ablate each cross-modal coupling of the graph transformer: the node-to-pair outer-product injection, the pair-to-node pooling, the triangle multiplicative updates, the pair axial attention, and the node self-attention. Each variant removes one coupling, and all models, including the full one, are trained in one shared configuration: learning rate $10^{-3}$ for both optimizers, weight decay 0.1, 25 warmup epochs, cosine decay floor 0.1, EMA decay 0.9988, self-conditioning probability 0.5, loss weights $\lambda_{\mathrm{edge}}{=}1$, $\lambda_{\mathrm{box}}{=}5$, and $\lambda_{\mathrm{GIoU}}{=}1$, box prior standard deviation 0.5, and all remaining values as in \cref{tab:supp_config}. The full-model row therefore differs from the generation benchmark, and comparisons are internal to the table. \Cref{tab:supp_arch_ablation} reports the results.

Removing the node-to-pair injection is the only ablation with a decisive effect: AllValid drops from 0.8574 to 0.6055, T-TV nearly doubles from 0.1257 to 0.2434, D-MMD rises from 0.0008 to 0.0063, and NVP falls to its lowest value. This component supplies the pair track with the current node representations at every layer, so without it pair features are limited to the initial relation embedding and geometry and cannot resolve how valid interactions depend on node identity. The remaining four ablations move every metric within a narrow band (AllValid 0.86--0.90, T-TV 0.12--0.15), with single-run differences on the scale of run-to-run variation and individual metrics occasionally favoring a variant. The clearest secondary effect is on the edge marginals, where removing the pair-to-node pooling or the pair axial attention raises E-MMD from 0.0031 to 0.0054 and 0.0058 ($1.7$--$1.9\times$), consistent with both feeding the refinement loop between the two tracks.

Because \cref{tab:supp_arch_ablation} removes one coupling at a time, a large drop appears only when no remaining coupling can take over. The node-to-pair injection is the node track's only path to the pair track, so removing it is decisive. Every other direction has two couplings, pair-to-node through pair-biased attention and pooling, and pair refinement through triangle multiplicative updates and pair axial attention, so removing one leaves the other to compensate. Gains on individual metrics therefore do not indicate that a coupling is unnecessary, since removing even the decisive node-to-pair injection improves six of the eleven metrics.

\begin{table*}[t]
  \centering
  \small
  \setlength{\tabcolsep}{3pt}
  \begin{tabular}{lccccccccccc}
    \toprule
    Model & N-MMD$\downarrow$ & F1-V$\uparrow$ & F1-A$\uparrow$ & F1-F$\uparrow$ & F1-BO$\uparrow$ & D-MMD$\downarrow$ & E-MMD$\downarrow$ & T-TV$\downarrow$ & AllValid$\uparrow$ & Discovery$\uparrow$ & NVP$\uparrow$ \\
    \midrule
    \ours & 0.0048 & 0.2652 & 0.4363 & 0.2841 & 0.2660 & 0.0008 & 0.0031 & 0.1257 & 0.8574 & 25.4 & 0.2140 \\
    w/o node$\to$pair & 0.0046 & 0.2803 & 0.4541 & 0.2988 & 0.2784 & 0.0063 & 0.0021 & 0.2434 & 0.6055 & 25.4 & 0.1525 \\
    w/o pair$\to$node & 0.0058 & 0.2937 & 0.4771 & 0.3131 & 0.2872 & 0.0002 & 0.0054 & 0.1499 & 0.8833 & 30.3 & 0.2490 \\
    w/o triangle updates & 0.0049 & 0.2732 & 0.4430 & 0.2912 & 0.2692 & 0.0009 & 0.0018 & 0.1162 & 0.8628 & 26.4 & 0.1831 \\
    w/o pair axial attention & 0.0056 & 0.3034 & 0.4793 & 0.3205 & 0.3016 & 0.0004 & 0.0058 & 0.1442 & 0.8647 & 24.4 & 0.1825 \\
    w/o node self-attention & 0.0050 & 0.2883 & 0.4686 & 0.3075 & 0.2823 & 0.0003 & 0.0036 & 0.1220 & 0.8950 & 26.4 & 0.2512 \\
    \bottomrule
  \end{tabular}
  \caption{Architecture coupling ablation: each variant removes one cross-modal coupling from the full model, and all models share one training configuration.}
  \label{tab:supp_arch_ablation}
\end{table*}

\section{The Stochasticity Parameter $\eta$}
\label{sec:supp_eta}

The parameter $\eta$ scales the source-directed refresh component of the label CTMC (\cref{sec:supp_flow_matching_derivations}) at sampling time, leaving the trained model and the box dynamics unchanged. For each
\[
  \eta \in \{0, 0.25, 0.5, 1, 2, 4, 5, 25, 50, 100, 200, 300, 500\},
\]
we evaluate the unconditional generation metrics (\cref{sec:supp_metrics}); $\eta=0$ is the configuration of the generation benchmark. \Cref{tab:supp_eta} reports the sweep.

The spatial F1 metrics are flat across the sweep, with F1-V within $[0.3803, 0.3904]$ over three orders of magnitude of $\eta$, matching the fact that the refresh jumps act only on the labels. Moderate $\eta$ improves validity and degree structure: AllValid rises from 0.8525 at $\eta=0$ to its peak 0.8792 at $\eta=25$, and D-MMD improves from 0.0011 to 0.0004, with N-MMD near its $\eta=0$ value throughout this range. The refresh jumps give the sampler repeated opportunities to revise tentative label assignments toward the learned posterior, concentrating mass on valid compositions.

The cost concentrates in the edge marginals: E-MMD grows by an order of magnitude beyond $\eta=25$, from 0.0019 at $\eta=0$ to 0.0376 at $\eta=500$, and T-TV roughly doubles, from 0.1554 to 0.3088, as refreshed labels increasingly reflect the uniform source rather than the data marginals. The high end instead buys structural novelty: Discovery and NVP reach their sweep maxima of 33.8 and 0.3094 at $\eta=500$. The parameter thus acts as an inference-time dial from distributional fidelity at small $\eta$, through validity at moderate $\eta$, to structural novelty at large $\eta$; the augmentation doses pool $\eta\in\{0,25,50\}$ from this range.

\begin{table*}[t]
  \centering
  \small
  \setlength{\tabcolsep}{4pt}
  \begin{tabular}{lccccccccccc}
    \toprule
    $\eta$ & N-MMD$\downarrow$ & F1-V$\uparrow$ & F1-A$\uparrow$ & F1-F$\uparrow$ & F1-BO$\uparrow$ & D-MMD$\downarrow$ & E-MMD$\downarrow$ & T-TV$\downarrow$ & AllValid$\uparrow$ & Discovery$\uparrow$ & NVP$\uparrow$ \\
    \midrule
    $0$ & 0.0015 & 0.3867 & 0.5904 & 0.4181 & 0.3222 & 0.0011 & 0.0019 & 0.1554 & 0.8525 & 26.4 & 0.2081 \\
    $0.25$ & 0.0015 & 0.3888 & 0.5924 & 0.4205 & 0.3239 & 0.0009 & 0.0023 & 0.1589 & 0.8535 & 29.4 & 0.2440 \\
    $0.5$ & 0.0014 & 0.3904 & 0.5946 & 0.4222 & 0.3253 & 0.0005 & 0.0035 & 0.1711 & 0.8722 & 27.7 & 0.2061 \\
    $1$ & 0.0016 & 0.3896 & 0.5919 & 0.4212 & 0.3249 & 0.0006 & 0.0035 & 0.1751 & 0.8686 & 24.5 & 0.2006 \\
    $2$ & 0.0016 & 0.3879 & 0.5893 & 0.4192 & 0.3242 & 0.0005 & 0.0050 & 0.2021 & 0.8631 & 25.1 & 0.2195 \\
    $4$ & 0.0016 & 0.3889 & 0.5907 & 0.4204 & 0.3246 & 0.0004 & 0.0076 & 0.2026 & 0.8671 & 25.1 & 0.2123 \\
    $5$ & 0.0017 & 0.3889 & 0.5905 & 0.4205 & 0.3247 & 0.0005 & 0.0061 & 0.2013 & 0.8697 & 23.4 & 0.2193 \\
    $25$ & 0.0019 & 0.3871 & 0.5894 & 0.4187 & 0.3249 & 0.0004 & 0.0240 & 0.2708 & 0.8792 & 24.5 & 0.2183 \\
    $50$ & 0.0022 & 0.3858 & 0.5874 & 0.4177 & 0.3232 & 0.0010 & 0.0285 & 0.2907 & 0.8601 & 22.1 & 0.2144 \\
    $100$ & 0.0025 & 0.3803 & 0.5842 & 0.4124 & 0.3208 & 0.0011 & 0.0348 & 0.3015 & 0.8560 & 24.5 & 0.2449 \\
    $200$ & 0.0028 & 0.3819 & 0.5851 & 0.4145 & 0.3200 & 0.0014 & 0.0332 & 0.2930 & 0.8505 & 27.7 & 0.2866 \\
    $300$ & 0.0032 & 0.3824 & 0.5863 & 0.4153 & 0.3203 & 0.0016 & 0.0438 & 0.3104 & 0.8495 & 31.9 & 0.2839 \\
    $500$ & 0.0030 & 0.3819 & 0.5850 & 0.4147 & 0.3208 & 0.0015 & 0.0376 & 0.3088 & 0.8485 & 33.8 & 0.3094 \\
    \bottomrule
  \end{tabular}
  \caption{Effect of the stochasticity parameter $\eta$ on the unconditional generation metrics; $\eta=0$ is the configuration of the generation benchmark.}
  \label{tab:supp_eta}
\end{table*}

\section{Number of Sampling Steps}
\label{sec:supp_sampling_steps}

We evaluate the same checkpoint across
\[
  K \in \{4, 8, 16, 32, 64, 128, 256, 512, 1024\}
\]
Euler steps and report the unconditional generation metrics (\cref{sec:supp_metrics}); $K=256$ is the configuration of the generation benchmark. \Cref{tab:supp_sampling_steps} reports the sweep.

Increasing $K$ monotonically improves semantic validity and degree structure: AllValid rises from 0.4048 at $K=4$ to 0.8590 at $K=1024$, and D-MMD falls from 0.0912 to 0.0005. Label-distribution fidelity follows up to a plateau, with T-TV falling from 0.3629 to its 0.1554 minimum at $K=256$ and E-MMD improving through $K=512$, and both moving mildly upward beyond it. Discovery and NVP are noisier but reach their maxima of 36.6 and 0.2587 at $K=1024$.

The spatial F1 metrics move in the opposite direction, from their maxima at $K=8$ (F1-V 0.4510) down to 0.3785 at $K=1024$. Coarse integration pulls boxes toward the clean-box posterior mean---with a single Euler step the box update lands exactly on it---so few-step sampling produces typical layouts that the matching-based F1 rewards, while the labels resolve too few CTMC jumps to form valid compositions. The benchmark setting $K=256$ sits at the plateau, where validity and distributional fidelity have converged while the spatial metrics give up little.

\begin{table*}[t]
  \centering
  \small
  \setlength{\tabcolsep}{4pt}
  \begin{tabular}{lccccccccccc}
    \toprule
    $K$ & N-MMD$\downarrow$ & F1-V$\uparrow$ & F1-A$\uparrow$ & F1-F$\uparrow$ & F1-BO$\uparrow$ & D-MMD$\downarrow$ & E-MMD$\downarrow$ & T-TV$\downarrow$ & AllValid$\uparrow$ & Discovery$\uparrow$ & NVP$\uparrow$ \\
    \midrule
    $4$ & 0.0024 & 0.4420 & 0.6346 & 0.4780 & 0.3625 & 0.0912 & 0.0195 & 0.3629 & 0.4048 & 10.3 & 0.0196 \\
    $8$ & 0.0014 & 0.4510 & 0.6699 & 0.4896 & 0.3663 & 0.0262 & 0.0133 & 0.2638 & 0.6136 & 28.0 & 0.0821 \\
    $16$ & 0.0012 & 0.4312 & 0.6506 & 0.4675 & 0.3540 & 0.0084 & 0.0066 & 0.2209 & 0.7376 & 24.6 & 0.1178 \\
    $32$ & 0.0013 & 0.4181 & 0.6335 & 0.4526 & 0.3432 & 0.0031 & 0.0033 & 0.1775 & 0.8125 & 27.5 & 0.1703 \\
    $64$ & 0.0013 & 0.4036 & 0.6131 & 0.4366 & 0.3341 & 0.0023 & 0.0025 & 0.1807 & 0.8235 & 25.2 & 0.1736 \\
    $128$ & 0.0014 & 0.3911 & 0.5980 & 0.4231 & 0.3249 & 0.0014 & 0.0022 & 0.1605 & 0.8450 & 24.6 & 0.1835 \\
    $256$ & 0.0015 & 0.3867 & 0.5904 & 0.4181 & 0.3222 & 0.0011 & 0.0019 & 0.1554 & 0.8525 & 26.4 & 0.2081 \\
    $512$ & 0.0018 & 0.3820 & 0.5805 & 0.4128 & 0.3188 & 0.0007 & 0.0017 & 0.1685 & 0.8575 & 18.3 & 0.1441 \\
    $1024$ & 0.0018 & 0.3785 & 0.5765 & 0.4091 & 0.3160 & 0.0005 & 0.0029 & 0.1729 & 0.8590 & 36.6 & 0.2587 \\
    \bottomrule
  \end{tabular}
  \caption{Effect of the number of Euler sampling steps $K$ on the unconditional generation metrics; $K=256$ is the configuration of the generation benchmark.}
  \label{tab:supp_sampling_steps}
\end{table*}

\section{Relative Instrument and Action Frequencies}
\label{sec:supp_frequency_stats}

\Cref{tab:supp_relative_frequencies} reports the relative frequencies of instrument and action labels across the Endoscapes-SG201 splits and the generated samples. Instrument percentages are normalized over the six instrument categories, and action percentages over the five action categories. The dataset is heavily imbalanced: Hook and Grasper together exceed 85\% of instrument occurrences, and Retract and Dissect exceed 85\% of actions, making faithful marginal reproduction a stringent test for generative models.

\ours closely matches the dataset marginals in both label groups. Every action predicate is recovered within 1.8\,pp of the reference, including the rare Grasp (3.9\% vs.\ 3.5\%) and Coagulate (1.4\% vs.\ 1.6\%), and every mid- and low-frequency instrument within one percentage point; the largest deviations are on the two dominant instruments, with Hook at 37.7\% vs.\ 34.2\% and Grasper at 47.8\% vs.\ 51.5\%. Among the baselines, DiffuseSG and DiGress overrepresent Dissect at the expense of Retract; DeFoG preserves instrument marginals but distorts the action distribution by overrepresenting Grasp and Coagulate; D3PM exhibits the most severe mode collapse, inflating Clip to 29.7\% (nearly $4{\times}$ the reference) and suppressing Coagulate entirely.

These marginal-level observations are consistent with the distributional metrics of the unconditional generation benchmark: the close match of \ours is reflected in its lowest T-TV and E-MMD, while D3PM's collapsed action distribution explains its high T-TV and zero AllValid. Accurate marginals are necessary but not sufficient for structural fidelity: DeFoG maintains reasonable instrument frequencies yet still incurs a high T-TV because its action-level distortions yield implausible triplet combinations.

\begin{table*}[t]
  \centering
  \small
  \setlength{\tabcolsep}{4pt}
  \begin{tabular}{lcccccc@{\hspace{1.5em}}ccccc}
    \toprule
    & \multicolumn{6}{c}{Instruments} & \multicolumn{5}{c}{Actions} \\
    \cmidrule(lr){2-7}\cmidrule(l){8-12}
    Source & HK & GP & CL & BP & IG & SC & Dis. & Ret. & Gr. & Cl. & Co. \\
    \midrule
    Train & 34.9 & 51.1 & 6.5 & 5.0 & 2.3 & 0.2 & 28.9 & 57.9 & 4.2 & 7.4 & 1.6 \\
    Val & 31.4 & 53.5 & 7.5 & 5.9 & 1.7 & 0.0 & 24.5 & 61.8 & 2.6 & 8.7 & 2.3 \\
    Test & 35.1 & 50.8 & 8.6 & 2.2 & 2.8 & 0.4 & 29.5 & 59.2 & 2.0 & 8.8 & 0.5 \\
    Entire dataset & 34.2 & 51.5 & 7.1 & 4.7 & 2.3 & 0.2 & 28.1 & 58.9 & 3.5 & 7.9 & 1.6 \\
    \midrule
    DiffuseSG & 38.8 & 49.6 & 4.3 & 4.1 & 3.1 & 0.1 & 38.3 & 52.6 & 3.2 & 4.9 & 1.0 \\
    DeFoG & 34.6 & 53.0 & 5.1 & 5.2 & 2.0 & 0.1 & 31.9 & 51.3 & 7.0 & 5.2 & 4.5 \\
    D3PM & 36.1 & 56.2 & 5.5 & 1.7 & 0.3 & 0.2 & 30.8 & 31.8 & 7.7 & 29.7 & 0.0 \\
    DiGress & 40.1 & 46.0 & 5.9 & 5.5 & 2.5 & 0.0 & 40.5 & 45.9 & 5.3 & 6.2 & 2.0 \\
    \ours & 37.7 & 47.8 & 6.9 & 5.7 & 1.8 & 0.2 & 29.0 & 57.1 & 3.9 & 8.5 & 1.4 \\
    \bottomrule
  \end{tabular}
  \caption{Relative frequencies (\%) of instrument and action labels across the Endoscapes-SG201 splits and the generated samples. Instrument percentages are normalized over the six instrument categories (Hook, Grasper, Clipper, Bipolar, Irrigator, Scissors) and action percentages over the five action categories (Dissect, Retract, Grasp, Clip, Coagulate).}
  \label{tab:supp_relative_frequencies}
\end{table*}

\section{Additional Datasets}
\label{sec:supp_additional_datasets}

We train \ours on three further scene-graph datasets. COCO-stuff~\citep{caesar2018coco} is described in \cref{sec:supp_conditional}. Visual Genome~\citep{krishna2017visual}, in its VG150 split~\citep{xu2017scene}, annotates natural images with 150 object classes and 50 predicates plus the no-relation label. CAT-SG~\citep{holm2025catsg} annotates cataract-surgery videos with 29 node classes covering anatomical structures and instruments and seven directed semantic actions plus the no-relation label, with splits by video; we retain the manually annotated semantic actions, and a frame is rejected when it contains a degenerate box, a self-loop, or distinct actions on the same ordered pair, since \ours represents each ordered pair with one relation.

\Cref{tab:supp_additional_datasets} reports the results, with all metrics as in \cref{sec:supp_metrics} against each dataset's test split. Because the metric definitions differ, the values are not comparable with those reported by \citet{xu2025diffusesg}.

The recipe transfers with the vocabulary and split swapped. On the two open-vocabulary datasets the distributional metrics are strong, with every MMD below 0.003 and near zero on COCO-stuff, while the class-based spatial F1 values are low: with 150--171 classes, a generated and a reference graph rarely share classes, so the all-pairs matching underlying the metric has little support, and only the class-agnostic F1-BO remains substantial. The structural-novelty metrics operate there in a near-degenerate regime: almost every real structure is unique, so a held-out structure can be generated only by an exact structural collision, and the Discovery values of 1.0 and 1.5 per 1{,}000 with NVP below 0.003 reflect this regime rather than sample quality. On CAT-SG, the compact surgical vocabulary keeps the validity and novelty metrics in the setting they were designed for; their values sit below the Endoscapes-SG201 counterparts, consistent with a larger vocabulary and video-level splits leaving fewer held-out structures within reach.

\begin{table*}[t]
  \centering
  \small
  \setlength{\tabcolsep}{4pt}
  \begin{tabular}{lccccccccccc}
    \toprule
    Dataset & N-MMD$\downarrow$ & F1-V$\uparrow$ & F1-A$\uparrow$ & F1-F$\uparrow$ & F1-BO$\uparrow$ & D-MMD$\downarrow$ & E-MMD$\downarrow$ & T-TV$\downarrow$ & AllValid$\uparrow$ & Discovery$\uparrow$ & NVP$\uparrow$ \\
    \midrule
    COCO-stuff & 0.0004 & 0.1797 & 0.1810 & 0.1775 & 0.4843 & 0.0002 & 0.0001 & 0.2448 & 0.8687 & 1.0 & 0.0012 \\
    Visual Genome & 0.0003 & 0.0595 & 0.0693 & 0.0622 & 0.2491 & 0.0020 & 0.0027 & 0.3272 & 0.6658 & 1.5 & 0.0022 \\
    CAT-SG & 0.0007 & 0.6713 & 0.8104 & 0.7030 & 0.6210 & 0.0087 & 0.0319 & 0.4397 & 0.5410 & 5.9 & 0.0938 \\
    \bottomrule
  \end{tabular}
  \caption{Unconditional generation of \ours on the additional datasets.}
  \label{tab:supp_additional_datasets}
\end{table*}

\section{Mixed Flow-Matching Dynamics}
\label{sec:supp_flow_matching_derivations}

This section derives the CTMC and ODE dynamics on the probability surface: the weak formulation, the marginal rates and velocity, and the partial forward equations they satisfy in each of the two times.

\subsection{The mixed law and weak notation}
For a bounded test function $f:\overline{\mathcal X}_{\mathrm D}\times\mathbb R^{4N}\to\mathbb R$, write
\begin{equation}
  \langle p_{t,\tilde t},f\rangle
  =\mathbb E\bigl[f(S_t,\mathbf B_{\tilde t})\bigr],
\end{equation}
where $\mathbf T_1\sim p_{\mathrm{data}}$, $\mathbf B_0\sim p_{\mathrm{noise}}^{\mathrm C}$, $\mathbf B_{\tilde t}=(1-\tilde t)\mathbf B_0+\tilde t\mathbf B_1$, and the coordinates of $S_t$ are conditionally independent, each following the conditional path
\begin{equation}
  \label{eq:supp_disc_conditional_path}
  p_t^d(a\mid S_1^d)=(1-\kappa_t)q_0^d(a)+\kappa_t\delta_{S_1^d}(a),
  \quad a\in\overline{\mathcal S}_d.
\end{equation}
All forward equations below are understood through this pairing.

Define the clean-label posterior and clean-box posterior mean
\begin{equation}
  \label{eq:supp_clean_posteriors}
  \begin{aligned}
    \pi_{t,\tilde t}^{d}(a\mid s,\mathbf b)
    &=\mathbb P(S_1^d=a\mid S_t=s,\mathbf B_{\tilde t}=\mathbf b),\\
    m_{t,\tilde t}^{\star}(\mathbf b;s)
    &=\mathbb E[\mathbf B_1\mid S_t=s,\mathbf B_{\tilde t}=\mathbf b].
  \end{aligned}
\end{equation}
These abbreviate the sampler's denoising quantities $p_{1\mid t,\tilde t}^{{\mathrm D},d}$ and $m_{1\mid t,\tilde t}^{\mathrm C}$. Throughout, $\pi_{t,\tilde t}^{d}$ and $m_{t,\tilde t}^{\star}$ denote the jointly continuous versions constructed in \cref{lem:field_regularity}.

Let $\mathcal F$ denote the class of test functions $f:\overline{\mathcal X}_{\mathrm D}\times\mathbb R^{4N}\to\mathbb R$ such that $f(s,\cdot)$ is continuously differentiable for every $s\in\overline{\mathcal X}_{\mathrm D}$, with $f$ and $\nabla_{\mathbf B}f$ bounded. For $f\in\mathcal F$, the partial generators induced by the marginal rates $R_{t,\tilde t}$ and velocity $v^{\star}_{t,\tilde t}$ (\cref{eq:supp_marginal_discrete_rate,eq:supp_marginal_velocity} below) are
\begin{equation}
  \label{eq:supp_partial_generators}
  \begin{aligned}
    (\mathcal L_{t,\tilde t}^{\mathrm D}f)(s,\mathbf B)
    &=\sum_{z\neq s}R_{t,\tilde t}(s,z;\mathbf B)
      \bigl[f(z,\mathbf B)-f(s,\mathbf B)\bigr],\\
    (\mathcal L_{t,\tilde t}^{\mathrm C}f)(s,\mathbf B)
    &=v^{\star}_{t,\tilde t}(\mathbf B;s)\cdot\nabla_{\mathbf B}f(s,\mathbf B).
  \end{aligned}
\end{equation}
For probability measures $\mu_t$ and an operator $\mathcal L$ acting on $\mathcal F$, we write $\partial_t\mu_t=\mathcal L^*\mu_t$ for the duality statement $\partial_t\langle\mu_t,f\rangle=\langle\mu_t,\mathcal Lf\rangle$ for every $f\in\mathcal F$.

\subsection{Discrete partial equation}
Fix the clean endpoint $S_1$. For $a\neq s^d$, the conditional coordinate rate underlying the sampler is
\begin{equation}
  \label{eq:supp_conditional_discrete_rate}
  r_{t,\eta}^{d}(s^d,a\mid S_1^d)
  =A_{t,\eta}\,\delta_{S_1^d}(a)+\eta\, q_0^d(a),
\end{equation}
with $A_{t,\eta}=(\dot\kappa_t+\eta\kappa_t)/(1-\kappa_t)$ and the diagonal set to the negative total exit rate. At $\eta=0$, this is the generating velocity of the mixture path \cref{eq:supp_disc_conditional_path} \citep[Thm.~2.3]{gat2024discrete}; the $\eta$ component is the path-preserving detailed-balance corrector \citep[Prop.~3.3]{campbell2024generative}. Hence, for every $\eta\ge0$ and fixed $\tilde t$, the CTMC with independent coordinates driven by \cref{eq:supp_conditional_discrete_rate} generates the conditional product path of the probability surface.

Averaging \cref{eq:supp_conditional_discrete_rate} over the clean-endpoint posterior extends the discrete flow-matching marginalization~\citep{gat2024discrete,campbell2024generative} to the mixed conditioning set: given $S_1$, the fixed box coordinate $\mathbf B_{\tilde t}$ is independent of $S_t$, so the tower property applies with $\mathbb E[\,\cdot\mid S_t,\mathbf B_{\tilde t}]$ in place of $\mathbb E[\,\cdot\mid S_t]$, and interchange of derivative and expectation is justified because the conditional exit rates are bounded on every truncated interval $[0,1-\varepsilon]$ and $f$ is bounded. For every $f\in\mathcal F$ this gives
\begin{equation}
  \label{eq:supp_discrete_weak_equation}
  \partial_t\langle p_{t,\tilde t},f\rangle
  =\langle p_{t,\tilde t},\mathcal L_{t,\tilde t}^{\mathrm D}f\rangle,
\end{equation}
\ie, $\partial_t p_{t,\tilde t}=(\mathcal L_{t,\tilde t}^{\mathrm D})^*p_{t,\tilde t}$, with off-diagonal marginal rates
\begin{equation}
  \label{eq:supp_marginal_discrete_rate}
  R_{t,\tilde t}(s,s^{d\leftarrow a};\mathbf b)
  =A_{t,\eta}\,\pi_{t,\tilde t}^{d}(a\mid s,\mathbf b)
   +\eta\, q_0^d(a),
  \quad a\neq s^d.
\end{equation}
The conditional $\eta=0$ bridge is one-way. After posterior averaging, however, the clean-label posterior can change following a jump, so the marginal chain may still revise a coordinate; the corrector adds explicit source-directed refresh moves while preserving the marginal path.

\subsection{Continuous partial equation}
At fixed $t$, the conditional box path is the straight line $\mathbf B_{\tilde t}=(1-\tilde t)\mathbf B_0+\tilde t\mathbf B_1$ with conditional velocity $\partial_{\tilde t}\mathbf B_{\tilde t}=\mathbf B_1-\mathbf B_0$, the Gaussian straight-line path of \citet[Thm.~3]{lipman2023flow}. The flow-matching marginalization \citep[Thm.~1]{lipman2023flow}---with the conditioning again enlarged by the fixed coordinate $S_t$, and differentiation under the expectation justified by bounded $\nabla_{\mathbf B}f$ and integrable $\mathbf B_1-\mathbf B_0$---gives, for every $f\in\mathcal F$,
\begin{equation}
  \label{eq:supp_continuous_weak_equation}
  \partial_{\tilde t}\langle p_{t,\tilde t},f\rangle
  =\langle p_{t,\tilde t},\mathcal L_{t,\tilde t}^{\mathrm C}f\rangle,
\end{equation}
\ie, $\partial_{\tilde t}p_{t,\tilde t}=(\mathcal L_{t,\tilde t}^{\mathrm C})^*p_{t,\tilde t}=-\nabla_{\mathbf B}\cdot\bigl(p_{t,\tilde t}v_{t,\tilde t}^{\star}\bigr)$, with
\begin{equation}
  \label{eq:supp_marginal_velocity}
  \begin{aligned}
  v_{t,\tilde t}^{\star}(\mathbf b;s)
  &=\mathbb E[\mathbf B_1-\mathbf B_0\mid S_t=s,\mathbf B_{\tilde t}=\mathbf b]\\
  &=\frac{m_{t,\tilde t}^{\star}(\mathbf b;s)-\mathbf b}{1-\tilde t},
  \end{aligned}
\end{equation}
which is the box velocity used by the sampler. The dependence on $t$ is essential: the optimal box field conditions on the currently corrupted semantic graph $S_t$.

\section{Clock Invariance and Conditional Boundary Laws}
\label{sec:supp_two_clock_theory}

This section gives the precise statement and proof of the clock-invariance theorem and the proof of the exact conditional boundary samplers.

\subsection{Regularity of the posterior fields}
Let $E=\overline{\mathcal X}_{\mathrm D}\times\mathbb R^{4N}$. Throughout \cref{sec:supp_flow_matching_derivations,sec:supp_two_clock_theory,sec:supp_masked_conditionals}, we work conditionally on a fixed active node count $N$, and all exactness statements refer to the population posterior fields $\pi_{t,\tilde t}^d$ and $m_{t,\tilde t}^{\star}$ (the unique population minimizers of the cross-entropy and squared-error objectives at $\lambda_{\mathrm{GIoU}}=0$; the GIoU term used in training acts as a geometric regularizer whose bias vanishes as $\tilde t\uparrow 1$). The graph labels take finitely many values, box coordinates lie in $[0,1]$, and the box source is Gaussian; consequently, the posterior fields are automatically regular.

\begin{lemma}[Regularity of the posterior fields]
\label{lem:field_regularity}
Assume each $q_0^d$ has full support on $\overline{\mathcal S}_d$. The posteriors \cref{eq:supp_clean_posteriors} admit versions that are jointly continuous in $(t,\tilde t,\mathbf b)$ on $[0,1)^2\times\mathbb R^{4N}$; fix these versions. For every $\varepsilon\in(0,1)$ there is $L_\varepsilon<\infty$ such that, for all $(t,\tilde t)\in[0,1-\varepsilon]^2$, $s\in\overline{\mathcal X}_{\mathrm D}$, and $\mathbf b,\mathbf b'\in\mathbb R^{4N}$,
\begin{gather*}
  \sum_{z\neq s}R_{t,\tilde t}(s,z;\mathbf b)\le L_\varepsilon,\\
  \sum_{z\neq s}\bigl|R_{t,\tilde t}(s,z;\mathbf b)-R_{t,\tilde t}(s,z;\mathbf b')\bigr|
  \le L_\varepsilon\|\mathbf b-\mathbf b'\|_2,\\
  \|v^{\star}_{t,\tilde t}(\mathbf b;s)-v^{\star}_{t,\tilde t}(\mathbf b';s)\|_2
  \le L_\varepsilon\|\mathbf b-\mathbf b'\|_2,\\
  \|v^{\star}_{t,\tilde t}(\mathbf b;s)\|_2
  \le L_\varepsilon\bigl(1+\|\mathbf b\|_2\bigr).
\end{gather*}
\end{lemma}

\begin{proof}
Write $\rho=(1-\tilde t)\sigma$, $w_{s,t}(S_1)=\prod_{d\in\mathcal D_{\mathrm D}}p_t^d(s^d\mid S_1^d)$, and $M=2\sqrt N$, so that $\|\mathbf B_1\|_2\le M$ because every box coordinate lies in $[0,1]$. Conditionally on $(S_1,\mathbf B_1)$, the variables $S_t$ and $\mathbf B_{\tilde t}$ are independent, $S_t$ has conditional probability mass function $w_{\cdot,t}(S_1)$, and $\mathbf B_{\tilde t}\sim\mathcal N(\tilde t\,\mathbf B_1,\rho^2I)$. Full support of $q_0^d$ and $\kappa_t<1$ give $w_{s,t}(S_1)\ge[(1-\kappa_t)\min_{d,a}q_0^d(a)]^{|\mathcal D_{\mathrm D}|}>0$ for $t<1$. Abbreviating the Gaussian factor $\Phi_{\mathbf b}=e^{-\|\mathbf b-\tilde t\mathbf B_1\|_2^2/(2\rho^2)}$, for every bounded measurable $g$,
\begin{equation}
\label{eq:supp_bayes_ratio}
  \mathbb E\bigl[g\mid S_t=s,\mathbf B_{\tilde t}=\mathbf b\bigr]
  =\frac{\mathbb E\bigl[g(S_1,\mathbf B_1)\,w_{s,t}(S_1)\,\Phi_{\mathbf b}\bigr]}
        {\mathbb E\bigl[w_{s,t}(S_1)\,\Phi_{\mathbf b}\bigr]}
\end{equation}
is a well-defined ratio with strictly positive denominator, and it is a version of the conditional expectation of $g(S_1,\mathbf B_1)$. Numerator and denominator are jointly continuous in $(t,\tilde t,\mathbf b)$ by dominated convergence, which yields the continuous versions of $\pi_{t,\tilde t}^d$ (take $g=\mathbf 1\{S_1^d=a\}$) and $m_{t,\tilde t}^{\star}$ (take $g$ to be the coordinates of $\mathbf B_1$).

Expanding the square in \cref{eq:supp_bayes_ratio} shows that, as a function of $\mathbf b$, the posterior $\nu_\theta$ of $(S_1,\mathbf B_1)$ given $(S_t=s,\mathbf B_{\tilde t}=\mathbf b)$ is an exponential family with natural parameter $\theta=\tilde t\,\mathbf b/\rho^2$ and sufficient statistic $\mathbf B_1$. Tweedie's formula \citep{efron2011tweedie}---here, differentiation of the log-partition function, which is finite and smooth because $\|\mathbf B_1\|_2\le M$---gives, for bounded $g$,
\[
  \nabla_{\mathbf b}\,\mathbb E_{\nu_\theta}[g]
  =\frac{\tilde t}{\rho^2}\,\mathrm{Cov}_{\nu_\theta}\bigl(g,\mathbf B_1\bigr).
\]
Since $\|\mathrm{Cov}_{\nu_\theta}(\mathbf B_1)\|_{\mathrm{op}}\le M^2$ and, by Cauchy--Schwarz, $\|\mathrm{Cov}_{\nu_\theta}(g,\mathbf B_1)\|_2\le\tfrac12M$ for $g$ valued in $[0,1]$, we obtain, uniformly in $s$, $\mathbf b$, $t\in[0,1)$, and $\tilde t\le1-\varepsilon$,
\begin{gather*}
  \|\nabla_{\mathbf b}\,m_{t,\tilde t}^{\star}(\mathbf b;s)\|_{\mathrm{op}}
  \le\frac{M^2}{\sigma^2\varepsilon^2},\\
  \|\nabla_{\mathbf b}\,\pi_{t,\tilde t}^d(a\mid s,\mathbf b)\|_2
  \le\frac{M}{2\sigma^2\varepsilon^2}.
\end{gather*}
The four bounds follow. First, $\pi_{t,\tilde t}^d\in[0,1]$ and continuity of $\dot\kappa$ on $[0,1-\varepsilon]$ give $\sum_{z\neq s}R_{t,\tilde t}(s,z;\mathbf b)\le|\mathcal D_{\mathrm D}|\max_d|\overline{\mathcal S}_d|\,(A_\varepsilon+\eta)$ with $A_\varepsilon=\sup_{t\le1-\varepsilon}A_{t,\eta}<\infty$. Second, the difference of two rates is $A_{t,\eta}$ times the difference of the corresponding posteriors, so the mean value theorem and the gradient bound on $\pi_{t,\tilde t}^d$ give the summed Lipschitz bound. Third, $\|v^{\star}_{t,\tilde t}(\mathbf b)-v^{\star}_{t,\tilde t}(\mathbf b')\|_2\le\bigl(M^2/(\sigma^2\varepsilon^2)+1\bigr)\varepsilon^{-1}\|\mathbf b-\mathbf b'\|_2$. Fourth, $\|m_{t,\tilde t}^{\star}\|_2\le M$ pointwise, since it is a conditional expectation of $\mathbf B_1$, so $\|v^{\star}_{t,\tilde t}(\mathbf b;s)\|_2\le(M+\|\mathbf b\|_2)/\varepsilon$. Taking $L_\varepsilon$ as the largest of these constants completes the proof.
\end{proof}

The lower bound on $w_{s,t}$ uses full support of $q_0^d$ on $\overline{\mathcal S}_d$, which holds for the uniform and marginal sources. For the masked source, $q_0^d=\delta_M$, and $p_{t,\tilde t}$ charges only the states compatible with a positive-probability clean graph, $\overline{\mathcal X}_M=\bigcup_{x:\,p_{\mathrm{data}}(S=x)>0}\prod_{d\in\mathcal D_{\mathrm D}}\{M,x^d\}$. Let $D=|\mathcal D_{\mathrm D}|$. For $s\in\overline{\mathcal X}_M$ with unmasked set $U=U(s)=\{d\in\mathcal D_{\mathrm D}:s^d\neq M\}$ and any clean graph $x$, $w_{s,t}(x)=\kappa_t^{|U|}(1-\kappa_t)^{D-|U|}\mathbf 1\{x^{U}=s^{U}\}$. Because the time factor depends only on $(s,t)$ and not on $(S_1,\mathbf B_1)$, it cancels identically between numerator and denominator in \cref{eq:supp_bayes_ratio}, giving
\[
  \mathbb E\bigl[g\mid S_t=s,\mathbf B_{\tilde t}=\mathbf b\bigr]
  =\frac{\mathbb E\bigl[g(S_1,\mathbf B_1)\,\mathbf 1\{S_1^{U}=s^{U}\}\,\Phi_{\mathbf b}\bigr]}
        {\mathbb E\bigl[\mathbf 1\{S_1^{U}=s^{U}\}\,\Phi_{\mathbf b}\bigr]}.
\]
Because $\mathbb P(S_1^{U}=s^{U})>0$ for every $s\in\overline{\mathcal X}_M$ and $\Phi_{\mathbf b}>0$ pointwise on $[0,1)\times\mathbb R^{4N}$, the denominator is strictly positive everywhere on $[0,1)^2\times\mathbb R^{4N}$, the resulting versions are $t$-independent and extend continuously down to $t=0$, and the Tweedie bounds and all four estimates of \cref{lem:field_regularity} hold uniformly on $[0,1-\varepsilon]^2$ with no lower restriction on $\kappa_t$. Moreover, $\overline{\mathcal X}_M$ is closed under positive-rate jumps: a refresh jump to $M$ shrinks $U$, while an unmasking jump $s\to s^{d\leftarrow a}$ with $\pi_{t,\tilde t}^d(a\mid s,\mathbf b)>0$ implies the existence of a clean graph $x$ with $p_{\mathrm{data}}(S=x)>0$, $x^{U}=s^{U}$, and $x^d=a$, so $s^{d\leftarrow a}\in\overline{\mathcal X}_M$. Since the sampler starts at the all-mask state in $\overline{\mathcal X}_M$, every statement of this section holds for the masked source with $\overline{\mathcal X}_{\mathrm D}$ replaced by $\overline{\mathcal X}_M$.

\subsection{Exact transport on the probability surface}
We restate the clock-invariance theorem with the coupling, the sampler construction, and every convention explicit.

\begin{theorem}[Clock invariance, full statement]
\label{thm:supp_two_clock_full}
Let $(S_1,\mathbf B_1)\sim p_{\mathrm{data}}$ on $\mathcal X_{\mathrm D}\times[0,1]^{4N}$ and $\mathbf B_0\sim p_{\mathrm{noise}}^{\mathrm C}=\mathcal N(\mathbf 0,\sigma^2I)$ be independent, let $\mathbf B_{\tilde t}=(1-\tilde t)\mathbf B_0+\tilde t\mathbf B_1$, and, conditionally on $S_1$, let the coordinates of $S_t$ be independent with law \cref{eq:supp_disc_conditional_path}, where each $q_0^d$ has full support and $\kappa$ is continuously differentiable on $[0,1)$ with $\kappa_0=0$, $0\le\kappa_t<1$ and $\dot\kappa_t\ge0$ for $t<1$, and $\kappa_t\to1$ as $t\uparrow1$. Let $p_{t,\tilde t}$ be the law of $(S_t,\mathbf B_{\tilde t})$, so $\langle p_{t,\tilde t},f\rangle=\mathbb E[f(S_t,\mathbf B_{\tilde t})]$. Let $\pi_{t,\tilde t}^d$ and $m_{t,\tilde t}^{\star}$ be the continuous versions of the posteriors \cref{eq:supp_clean_posteriors} provided by \cref{lem:field_regularity}, and define the rates $R_{t,\tilde t}$ by \cref{eq:supp_marginal_discrete_rate}, the velocity $v^{\star}_{t,\tilde t}$ by \cref{eq:supp_marginal_velocity}, and the partial generators $\mathcal L^{\mathrm D}_{t,\tilde t}$, $\mathcal L^{\mathrm C}_{t,\tilde t}$ by \cref{eq:supp_partial_generators}. Let $\gamma(\tau)=(t(\tau),\tilde t(\tau))$ with $t(\tau)=\int_0^\tau\alpha(r)\,\mathrm dr$ and $\tilde t(\tau)=\int_0^\tau\beta(r)\,\mathrm dr$ for nonnegative integrable $\alpha,\beta$, $\gamma([0,1))\subset[0,1)^2$, and $\gamma(\tau)\to(1,1)$ as $\tau\uparrow1$, and set $\mathcal G_\tau=\alpha(\tau)\mathcal L^{\mathrm D}_{\gamma(\tau)}+\beta(\tau)\mathcal L^{\mathrm C}_{\gamma(\tau)}$. Then:
\begin{enumerate}
  \item For every $f\in\mathcal F$ and $(t,\tilde t)\in[0,1)^2$,
  \[
    \partial_t\langle p_{t,\tilde t},f\rangle
    =\langle p_{t,\tilde t},\mathcal L^{\mathrm D}_{t,\tilde t}f\rangle,
    \quad
    \partial_{\tilde t}\langle p_{t,\tilde t},f\rangle
    =\langle p_{t,\tilde t},\mathcal L^{\mathrm C}_{t,\tilde t}f\rangle.
  \]
  \item There is a unique-in-law c\`adl\`ag process $(S_\tau,\mathbf B_\tau)_{\tau<1}$ with initial law $p_{\mathrm{noise}}$ that follows $\mathrm d\mathbf B_\tau/\mathrm d\tau=\beta(\tau)\,v^{\star}_{\gamma(\tau)}(\mathbf B_\tau;S_\tau)$ between jumps and jumps from $s$ to $z\neq s$ with intensity $\alpha(\tau)\,R_{\gamma(\tau)}(s,z;\mathbf B_\tau)$. Its time marginals $(\nu_\tau)_{\tau<1}$ form the unique weakly continuous family of probability measures satisfying $\sup_{\tau\le\tau^\ast}\int_E\|\mathbf b\|_2\,\nu_\tau(\mathrm ds,\mathrm d\mathbf b)<\infty$ for every $\tau^\ast<1$ and the hybrid forward equation
  \begin{equation}
    \label{eq:supp_hybrid_forward}
    \langle\nu_\tau,f\rangle
    =\langle p_{\mathrm{noise}},f\rangle
    +\int_0^\tau\langle\nu_r,\mathcal G_rf\rangle\,\mathrm dr
  \end{equation}
  for all $f\in\mathcal F$ and $\tau<1$, and $\nu_\tau=p_{t(\tau),\tilde t(\tau)}$ for every $\tau<1$.
  \item $\langle\nu_\tau,f\rangle\to\langle p_{\mathrm{data}},f\rangle$ as $\tau\uparrow1$ for every bounded continuous $f$.
\end{enumerate}
\end{theorem}

\begin{proof}
\emph{Partial equations.} Part 1 is \cref{eq:supp_discrete_weak_equation,eq:supp_continuous_weak_equation}, obtained in \cref{sec:supp_flow_matching_derivations} from the flow-matching marginalization identities of \citet[Prop.~3.1]{campbell2024generative}, \citet[Thm.~2.2]{gat2024discrete}, and \citet[Thm.~1]{lipman2023flow} under the mixed conditioning on $(S_t,\mathbf B_{\tilde t})$.

\emph{The surface solves the hybrid forward equation.} Write $F_f(t,\tilde t)=\langle p_{t,\tilde t},f\rangle$ for $f\in\mathcal F$. Expressing the two expectations of part 1 through the coupling $(S_1,\mathbf B_1,\mathbf B_0)$ writes $\partial_t F_f(t,\tilde t)=\mathbb E\bigl[\sum_s w_{s,t}(S_1)(\mathcal L_{t,\tilde t}^{\mathrm D}f)(s,\mathbf B_{\tilde t})\bigr]$ and $\partial_{\tilde t} F_f(t,\tilde t)=\mathbb E\bigl[\sum_s w_{s,t}(S_1)(\mathcal L_{t,\tilde t}^{\mathrm C}f)(s,\mathbf B_{\tilde t})\bigr]$. On every truncated square $[0,1-\varepsilon]^2$, both integrands are jointly continuous in $(t,\tilde t)$ by \cref{lem:field_regularity} and dominated by integrable envelopes ($2L_\varepsilon\|f\|_\infty$ and $L_\varepsilon(1+\|\mathbf B_0\|_2+M)\|\nabla_{\mathbf B}f\|_\infty$, respectively). Dominated convergence therefore shows that $\partial_t F_f$ and $\partial_{\tilde t} F_f$ are jointly continuous on $[0,1)^2$, so $F_f\in C^1([0,1)^2)$. Along the absolutely continuous clock $\gamma$, the classical chain rule holds for almost every $\tau$:
\[
  \begin{aligned}
  \frac{\mathrm d}{\mathrm d\tau}F_f(\gamma(\tau))
  &=\alpha(\tau)\,\partial_tF_f(\gamma(\tau))
   +\beta(\tau)\,\partial_{\tilde t}F_f(\gamma(\tau))\\
  &=\langle p_{\gamma(\tau)},\mathcal G_\tau f\rangle.
  \end{aligned}
\]
Integrating from $0$ to $\tau$ and using $p_{\gamma(0)}=p_{0,0}=p_{\mathrm{noise}}$ shows that $(p_{\gamma(\tau)})_{\tau<1}$ satisfies \cref{eq:supp_hybrid_forward}, and clearly $\sup_{\tau\le\tau^\ast}\mathbb E\|\mathbf B_{\tilde t(\tau)}\|_2\le\sigma\sqrt{4N}+M<\infty$. Componentwise monotonicity gives $\alpha,\beta\ge0$ almost everywhere, so the scaled categorical operator remains a valid CTMC generator.

\emph{Well-posedness of the sampler and uniqueness.} Fix $\tau^\ast<1$ and choose $\varepsilon$ with $\gamma([0,\tau^\ast])\subset[0,1-\varepsilon]^2$. By \cref{lem:field_regularity}, the total jump intensity at clock time $\tau$ is at most $\alpha(\tau)L_\varepsilon$, whose integral over $[0,\tau^\ast]$ is finite, so the process makes finitely many jumps on $[0,\tau^\ast]$ almost surely; between jumps, the Lipschitz and linear-growth bounds on the drift give a unique global Carath\'eodory solution of the box ODE. Iterating over the jump times constructs the piecewise-deterministic process of part 2 and determines its law uniquely \citep{davis1993markov}. Because categorical jumps leave $\mathbf B_\tau$ unchanged, the linear-growth bound gives $\frac{\mathrm d}{\mathrm d\tau}(1+\|\mathbf B_\tau\|_2)\le\beta(\tau)L_\varepsilon(1+\|\mathbf B_\tau\|_2)$ almost everywhere, so Gronwall's inequality yields $1+\|\mathbf B_\tau\|_2\le(1+\|\mathbf B_0\|_2)\exp(L_\varepsilon\tilde t(\tau))$ for all $\tau\le\tau^\ast$. Hence the exit times $\tau_R=\inf\{\tau\le\tau^\ast:\|\mathbf B_\tau\|_2\ge R\}$ satisfy $\mathbb P(\tau_R<\tau^\ast)\to0$ as $R\to\infty$. Dynkin's formula shows that the marginals of this process satisfy \cref{eq:supp_hybrid_forward}. Conversely, on each compact ball $\{\|\mathbf b\|_2\le R\}$ the stopped generator has bounded rates and bounded Lipschitz drift, so the stopped time-augmented martingale problem is well posed and its one-dimensional marginals are uniquely determined by \cref{eq:supp_hybrid_forward} on compactly supported test functions in $\mathcal F$ \citep[Ch.~4]{ethier1986markov}; localizing as $R\to\infty$ under the uniform first-moment bound shows that any two admissible solutions of \cref{eq:supp_hybrid_forward} with the same initial law coincide on $[0,\tau^\ast]$. Since $\tau^\ast<1$ was arbitrary and $(p_{\gamma(\tau)})$ solves \cref{eq:supp_hybrid_forward}, we conclude $\nu_\tau=p_{\gamma(\tau)}$ for all $\tau<1$.

\emph{Endpoint convergence.} Let $D=|\mathcal D_{\mathrm D}|$. By \cref{eq:supp_disc_conditional_path},
\[
  \mathbb P(S_t\neq S_1)
  \le\sum_{d\in\mathcal D_{\mathrm D}}\mathbb P(S_t^d\neq S_1^d)
  \le D(1-\kappa_t)\longrightarrow0
\]
as $t\uparrow1$, and $\|\mathbf B_{\tilde t}-\mathbf B_1\|_2=(1-\tilde t)\|\mathbf B_0-\mathbf B_1\|_2\to0$ almost surely as $\tilde t\uparrow1$. Hence $(S_{t(\tau)},\mathbf B_{\tilde t(\tau)})\to(S_1,\mathbf B_1)$ in probability, and therefore in distribution, as $\tau\uparrow1$. Since $(S_1,\mathbf B_1)\sim p_{\mathrm{data}}$ and $\nu_\tau=p_{\gamma(\tau)}$, part 3 follows.
\end{proof}

If the clock reaches one coordinate of the boundary early at $\tau_0\in(0,1)$, the completed coordinate converges almost surely along the sample path, so the process extends continuously across $\tau_0$ and resumes with only the remaining partial generator active. Specifically, if $t(\tau_0)=1$ and $\tilde t(\tau_0)<1$, the tower property on $\nu_\tau=p_{\gamma(\tau)}$ gives $\mathbb E[1-\pi_{\gamma(\tau)}^d(S_\tau^d\mid S_\tau,\mathbf B_\tau)]=\mathbb P(S_{t(\tau)}^d\neq S_1^d)\le 1-\kappa_{t(\tau)}$, which cancels the $(1-\kappa_t)^{-1}$ factor in $A_{t,\eta}$. Integrating over $[0,\tau_0)$ bounds the expected total number of discrete jumps by $D\int_0^1(\dot\kappa_t+\eta(\kappa_t+1))\,\mathrm dt\le D(1+2\eta)<\infty$, so $S_\tau$ makes finitely many jumps on $[0,\tau_0)$ almost surely and settles to a pathwise limit $S_{\tau_0^-}\sim p_{\mathrm{data}}(S)$; holding $S_\tau\equiv S_{\tau_0^-}$ for $\tau\in[\tau_0,1)$ then evolves $\mathbf B_\tau$ under the clean-label conditional field below. Symmetrically, if $\tilde t(\tau_0)=1$ and $t(\tau_0)<1$, Jensen's inequality on \cref{eq:supp_marginal_velocity} gives $\mathbb E\bigl[\int_0^{\tau_0}\beta(\tau)\|v^{\star}_{\gamma(\tau)}(\mathbf B_\tau;S_\tau)\|_2\,\mathrm d\tau\bigr]\le\mathbb E\|\mathbf B_1-\mathbf B_0\|_2<\infty$, so $\mathbf B_\tau$ has finite total variation almost surely on $[0,\tau_0)$ and converges almost surely to $\mathbf B_{\tau_0^-}\sim p_{\mathrm{data}}(\mathbf B)$, after which $S_\tau$ evolves under the clean-box conditional rates below.

The speed factors $\alpha,\beta$ in $\mathcal G_\tau$ are necessary. For example, a clock $t(\tau)=\tau^2$ has derivative $2\tau$; evaluating the unscaled categorical rates at $t=\tau^2$ would follow $\partial_t p$ rather than the required derivative $2\tau\,\partial_t p$.

\subsection{Conditional boundary laws}
\begin{proof}[Proof of the exact conditional boundary samplers]
Fix $s^\star$ with $p_{\mathrm{data}}(S=s^\star)>0$. Conditioning the mixed law on $S_1=s^\star$ and setting $t=1$ gives the box path
\[
  p_{1,\tilde t}(\mathbf b\mid s^\star)
  =\mathbb E\left[
    \delta_{(1-\tilde t)\mathbf B_0+\tilde t\mathbf B_1}(\mathbf b)
    \mid S_1=s^\star
  \right].
\]
Repeating \cref{eq:supp_continuous_weak_equation} under this conditional law shows that its velocity is $v_{1,\tilde t}^{\star}(\mathbf b;s^\star)$. The path starts from $p_{\mathrm{noise}}^{\mathrm C}$ and converges to $p_{\mathrm{data}}(\mathbf B\mid S=s^\star)$.

Conversely, for $p_{\mathrm{data}}(\mathbf B)$-almost every $\mathbf b^\star$ (where a regular conditional $p_{\mathrm{data}}(S\mid\mathbf B=\mathbf b^\star)$ is defined), conditioning on $\mathbf B_1=\mathbf b^\star$ and setting $\tilde t=1$ gives
\[
  p_{t,1}(s\mid\mathbf b^\star)
  =\mathbb E\left[
    \prod_{d\in\mathcal D_{\mathrm D}}p_t^d(s^d\mid S_1^d)
    \mid\mathbf B_1=\mathbf b^\star
  \right].
\]
The posterior-averaging argument in \cref{eq:supp_discrete_weak_equation} applies conditionally and yields the rates $R_{t,1}(s,z;\mathbf b^\star)$. The path starts from $\prod_dq_0^d$ and converges to $p_{\mathrm{data}}(S\mid\mathbf B=\mathbf b^\star)$. The claims do not extend automatically to conditioning values outside the support of the corresponding data marginal.
\end{proof}

The two boundary paths imply the exact factorizations
\[
  \begin{aligned}
  p_{\mathrm{data}}(S,\mathbf B)
  &=p_{\mathrm{data}}(S)\,p_{\mathrm{data}}(\mathbf B\mid S)\\
  &=p_{\mathrm{data}}(\mathbf B)\,p_{\mathrm{data}}(S\mid\mathbf B),
  \end{aligned}
\]
realized by different clocks of the same posterior fields. This is endpoint-law equivalence; the two factorizations need not induce the same coupling between source and target samples.

\section{Masked-Source Full Conditionals and Graph Pseudolikelihood}
\label{sec:supp_masked_conditionals}

This section proves the masked-conditional recovery proposition and derives the choice of the query time $t^\star$. The absorbing-discrete sequence identity is studied by \citet{ou2025absorbing}; here the conditioning event also includes the clean continuous layout and the categorical coordinates contain heterogeneous node and directed-edge alphabets.

\subsection{Proof of full-conditional recovery}
\begin{proof}[Proof of the masked-conditional recovery proposition]
Fix a clean layout $b$ from a $p_{\mathrm{data}}(\mathbf B)$-full-measure set on which a regular conditional $p_{\mathrm{data}}(\cdot\mid b)$ is defined, and write $x\in\mathcal X_{\mathrm D}$ for a possible clean categorical graph. For a partially masked state $s$ with unmasked set $U=U(s)=\{j\in\mathcal D_{\mathrm D}:s^j\neq M\}$ and revealed values $s^{U}$ satisfying $\mathbb P(S_1^{U}=s^{U}\mid\mathbf B_1=b)>0$, let $D=|\mathcal D_{\mathrm D}|$. Because $M$ is not a clean label and $q_0^d=\delta_M$ for every $d$, the probability of observing $s$ given $S_1=x$ is
\begin{equation}
\label{eq:mask_pattern_likelihood}
 \mathbb P(S_t=s\mid S_1=x)
 =
 \kappa_t^{|U|}(1-\kappa_t)^{D-|U|}
 \mathbf 1\!\left\{x^{U}=s^{U}\right\}:
\end{equation}
every revealed coordinate must retain its clean value and contributes $\kappa_t$, while every masked coordinate contributes $1-\kappa_t$. Conditioning additionally on $\mathbf B_1=b$ and applying Bayes' rule gives
\begin{align}
 &\mathbb P(S_1=x\mid S_t=s,\mathbf B_1=b) \nonumber\\
 &\quad=
 \frac{
 p_{\mathrm{data}}(x\mid b)
 \mathbf 1\!\left\{x^{U}=s^{U}\right\}
 }{
 \sum_{x'}p_{\mathrm{data}}(x'\mid b)
 \mathbf 1\!\left\{x'^{U}=s^{U}\right\}
 }.
\label{eq:masked_joint_posterior}
\end{align}
The factor $\kappa_t^{|U|}(1-\kappa_t)^{D-|U|}$ cancels because it depends on the observed mask pattern but not on the unknown clean labels. Marginalizing \cref{eq:masked_joint_posterior} over all coordinates except $d$ yields the claim: if $d\in U$, the event itself fixes $S_1^d=s^d$; if $d\notin U$, the remaining posterior is exactly the data conditional given the revealed graph and layout.
\end{proof}

\subsection{Single-mask pseudolikelihood}
For a clean graph $s$ and coordinate $d$, let $s[\mathcal D_{\mathrm D}\setminus\{d\}]$ denote the augmented state that agrees with $s$ on every coordinate except $d$, which is set to $M$.

\begin{corollary}[Graph full conditionals]
\label{cor:single_mask_full_conditional}
Under the assumptions of the masked-conditional recovery proposition,
\begin{equation}
\label{eq:single_mask_full_conditional}
 \begin{aligned}
 &p_{1\mid t,1}^{{\mathrm D},d}
 \left(
 a\mid S_t=s[\mathcal D_{\mathrm D}\setminus\{d\}],
 \mathbf B_1=b
 \right)\\
 &\quad=
 p_{\mathrm{data}}
 \left(S^d=a\mid S^{-d}=s^{-d},\mathbf B=b\right)
 \end{aligned}
\end{equation}
for every $t$ with $0<\kappa_t<1$.
\end{corollary}

The conditional pseudolikelihood of graph semantics given a layout is therefore
\begin{equation}
\label{eq:data_graph_pseudolikelihood}
 \operatorname{PL}_{\mathrm{data}}(s\mid b)
 =
 \prod_{d}
 p_{\mathrm{data}}(S^d=s^d\mid S^{-d}=s^{-d},\mathbf B=b),
\end{equation}
and by \cref{cor:single_mask_full_conditional}, SG-PLL is precisely $D^{-1}\log\operatorname{PL}_{\mathrm{data}}(s\mid b)$. This is the classical pseudolikelihood construction of \citet{besag1975statistical}, specialized to a directed scene graph and conditioned on its continuous layout. It is generally \emph{not} the joint log-likelihood $\log p_{\mathrm{data}}(s\mid b)$. Under strict positivity on the finite categorical state space, the collection of compatible full conditionals uniquely determines the joint distribution~\citep{brook1964distinction}. With hard support constraints, the same ratio argument identifies probability only within connected components of the support graph formed by positive-probability single-coordinate edits; we therefore use SG-PLL as a local consistency functional rather than claiming an exact normalized likelihood.

\subsection{Choice of the single-mask query time}
The one-mask queries evaluate the clean-label posterior at a query time $t^\star$ that must be fixed. Since all $D$ coordinates are corrupted independently, the probability that the corruption produces exactly one mask is
\begin{equation}
\label{eq:single_mask_probability}
 P_{1\mathrm{mask}}(t)=D(1-\kappa_t)\kappa_t^{D-1}.
\end{equation}
Differentiation with respect to $\kappa_t$ gives $P'_{1\mathrm{mask}}(t)\propto D-1-D\kappa_t$. For $D>1$, the unique interior maximizer is
\begin{equation}
\label{eq:single_mask_optimal_kappa}
 \kappa_{t^\star}=1-\frac{1}{D},
\end{equation}
while for $D=1$ the maximum sits at the boundary $\kappa_t=0$. Because the exact population identity in \cref{cor:single_mask_full_conditional} is independent of $t$ for all $0<\kappa_t<1$, querying at $t^\star=\kappa^{-1}(1-1/D)$ is an inference-time choice that places the query where one-mask contexts occur most frequently during training.

\subsection{Entropy interpretation}
Taking the expectation of SG-PLL under $p_{\mathrm{data}}$ gives
\begin{equation}
\label{eq:sgpll_entropy}
 -\mathbb E[\mathrm{SG\text{-}PLL}(S,\mathbf B)]
 =
 \frac{1}{D}\sum_{d\in\mathcal D_{\mathrm D}}H(S^d\mid S^{-d},\mathbf B).
\end{equation}
Han's entropy inequality~\citep{han1978nonnegative}, applied conditionally on $\mathbf B$, implies
\begin{equation}
\label{eq:sgpll_entropy_bound}
 \sum_{d\in\mathcal D_{\mathrm D}}H(S^d\mid S^{-d},\mathbf B)
 \le H(S\mid\mathbf B).
\end{equation}
Hence the expected negative SG-PLL is no larger than the conditional joint entropy per token. Exponentiating a sample's negative SG-PLL therefore yields a useful \emph{pseudoperplexity}.

\section{Evaluation Metrics}
\label{sec:supp_metrics}

This section gives formal definitions of the metrics reported for unconditional generation. Let $\mathcal G_{\mathrm{gen}}$ denote the set of generated graphs; the distributional and spatial metrics compare it against the test split as reference set $\mathcal G_{\mathrm{ref}}$. An edge is \emph{positive} when it carries a relation other than the no-relation label; $\mathcal E^{+}(g)$ denotes the positive directed edges of graph $g$.

\subsection{MMD metrics}

The Maximum Mean Discrepancy (MMD) measures the distance between the distributions of generated and reference graphs in a reproducing kernel Hilbert space. Following~\citet{xu2025diffusesg}, each graph is summarized by a histogram $\mathbf h_g$ normalized to a probability vector, and the squared MMD is computed with the Gaussian kernel $k(\mathbf h,\mathbf h')=\exp\bigl(-\|\mathbf h-\mathbf h'\|^2/(2\sigma^2)\bigr)$ with $\sigma=1$:
\begin{equation}
    \begin{aligned}
    \mathrm{MMD}^2(\mathcal G_{\mathrm{gen}},\mathcal G_{\mathrm{ref}})
    ={}& \overline k(\mathcal G_{\mathrm{gen}},\mathcal G_{\mathrm{gen}})
    + \overline k(\mathcal G_{\mathrm{ref}},\mathcal G_{\mathrm{ref}}) \\
    &- 2\,\overline k(\mathcal G_{\mathrm{gen}},\mathcal G_{\mathrm{ref}}),
    \end{aligned}
\end{equation}
where $\overline k(\mathcal A,\mathcal B)=\frac{1}{|\mathcal A||\mathcal B|}\sum_{g\in\mathcal A}\sum_{g'\in\mathcal B}k(\mathbf h_g,\mathbf h_{g'})$. The three variants differ only in the histogram.

\paragraph{N-MMD (node MMD).}
For each graph, count the occurrences of each of the $C_o$ object classes among its nodes and normalize by the node count.

\paragraph{E-MMD (edge MMD).}
For each graph, count the occurrences of each of the $C_r-1$ positive relations among its positive edges and normalize by the positive-edge count. Graphs with zero positive edges are excluded from the kernel computation.

\paragraph{D-MMD (degree MMD).}
Symmetrize the positive edges: nodes $i$ and $j$ are neighbors when at least one directed positive edge connects them, and the degree of a node is its number of neighbors. For each graph, collect the degrees of all nodes with at least one neighbor and normalize by the number of such nodes; a graph with zero positive edges contributes the indicator histogram at degree zero.

\subsection{Triplet total variation}

Let $\mathcal T$ be the set of all $C_o^2(C_r{-}1)$ combinations $(o,r,o')$ of two object classes and a positive relation, and for a set of graphs $\mathcal G$ let $f_{\mathcal G}(\tau)$ be the relative frequency of $\tau\in\mathcal T$ among all positive edges of $\mathcal G$. The triplet total variation is
\begin{equation}
    \text{T-TV} = \frac{1}{2} \sum_{\tau \in \mathcal T} \bigl|f_{\mathcal G_{\mathrm{gen}}}(\tau) - f_{\mathcal G_{\mathrm{ref}}}(\tau)\bigr|.
\end{equation}

\subsection{Spatial F1 metrics}

The spatial F1 metrics score generated layouts by intersection-over-union (IoU) matching against reference layouts, following the protocol of~\citet{xu2025diffusesg}. Boxes are compared with $\mathrm{IoU}(b,b')=|b\cap b'|/|b\cup b'|$, where $|\cdot|$ denotes area. For every pair of a generated graph $g$ and a reference graph $r$ and every threshold $\tau\in\{0.05,0.10,\dots,0.50\}$, a maximum-cardinality bipartite matching $M$ is computed between the nodes of $g$ and $r$, where nodes $i$ and $j$ may be matched when $\mathrm{IoU}(b_i,b_j)\ge\tau$ and, for the class-based variants, their classes agree. Each graph pair and threshold yields a score, and the reported metric is the mean over all generated--reference pairs and all thresholds.

\paragraph{F1-BO (box only).}
The matching drops the class constraint, and the pair score is $2|M|/(N_g+N_r)$, where $N_g$ and $N_r$ are the node counts of the two graphs.

\paragraph{F1-V, F1-A, and F1-F.}
For each class $c$, let $\mathrm{tp}_c$ be the number of matched node pairs of class $c$ and $n_c^{g}$, $n_c^{r}$ the counts of class $c$ in the two graphs, giving the class-level score $F_{1,c}=2\,\mathrm{tp}_c/(n_c^{g}+n_c^{r})$. The pair score is the weighted mean of $F_{1,c}$ over the classes present in both graphs, with uniform weights for F1-V and, for F1-A and F1-F, weights proportional to the total box area and the total occurrence count of each class over the reference split.

\subsection{Surgical-validity and structural-novelty metrics}

For a graph $g$, write $\mathrm{triplets}(g)=\{(o_i,r_{ij},o_j):(i,j)\in\mathcal E^{+}(g)\}$ for its set of class-level triplets. On Endoscapes-SG201, the support $\mathcal S$ of surgically valid triplets contains 28 elements.

\paragraph{AllValid.}
AllValid is the fraction of generated graphs that contain at least one positive edge and whose triplets all belong to $\mathcal S$:
\begin{equation}
    \mathrm{AllValid}
    =
    \frac{1}{|\mathcal G_{\mathrm{gen}}|}
    \sum_{g \in \mathcal G_{\mathrm{gen}}}
    \mathbf 1\bigl[
        \mathcal E^{+}(g)\neq\emptyset
        \wedge
        \mathrm{triplets}(g)\subseteq\mathcal S
    \bigr].
\end{equation}

\paragraph{Structural identity.}
Two graphs are the same when there is an isomorphism between them that preserves all node and edge labels; bounding boxes are excluded. Membership in a graph set is always understood up to this equivalence. Up to it, the training split contains 336 distinct structures, and the held-out set $\mathcal H=\mathcal D\setminus\mathcal D_{\mathrm{train}}$ contains 81: the structures the dataset exhibits but the training split never shows.

\paragraph{Discovery.}
Discovery is the number of generated graphs per 1{,}000 that lie in $\mathcal H$:
\begin{equation}
    \mathrm{Discovery}
    =
    \frac{1{,}000}{|\mathcal G_{\mathrm{gen}}|}
    \sum_{g \in \mathcal G_{\mathrm{gen}}}
    \mathbf 1\!\left[g\in\mathcal H\right].
\end{equation}
Every structure in $\mathcal H$ occurs in the dataset and lies outside the training split, so each graph counted by Discovery automatically has all its triplets in $\mathcal S$ and lies outside $\mathcal D_{\mathrm{train}}$.

\paragraph{NVP.}
Novel-valid precision is computed over the generated graphs that pass two gates: validity, $\mathrm{triplets}(g)\subseteq\mathcal S$, and novelty, $g\notin\mathcal D_{\mathrm{train}}$. Writing $\mathcal N$ for the set of graphs passing both,
\begin{equation}
    \mathrm{NVP}
    =
    \frac{\bigl|\{g\in\mathcal N: g\in\mathcal H\}\bigr|}{|\mathcal N|}.
\end{equation}
NVP is undefined when $\mathcal N$ is empty. Because it is a rate over the gated subpopulation rather than a count, it is invariant to the number of graphs drawn.

\section{Baseline Adaptations for Endoscapes-SG201}
\label{sec:supp_baseline_adaptations}

Evaluating the graph-generation baselines on Endoscapes-SG201 requires three common changes: preserving directed edges, since Endoscapes relations are directed while DiGress~\citep{vignac2023digress} and D3PM~\citep{austin2021structured} assume undirected graphs; handling partially grounded nodes, \ie, nodes that participate in the relational structure but lack a bounding-box annotation; and generating bounding boxes from natively discrete models. In all four baselines, relations are represented on ordered node pairs, and box supervision, sampling, and evaluation are masked for partially grounded nodes.

DiffuseSG~\citep{xu2025diffusesg} already generates continuous node attributes and represents bounding boxes natively.

DeFoG~\citep{qin2024defog}, DiGress, and D3PM are purely discrete. Each node is represented by one categorical token that combines its object class with a box code, the index of the nearest center of a 64-center $k$-means codebook fitted to the training-split boxes; ordered-pair tokens carry the six relation labels. Generation is then the joint prediction of class-and-box tokens and relation tokens within each model's native framework, discrete flow matching for DeFoG and discrete denoising diffusion for DiGress and D3PM. Decoding replaces each box code with its codebook center.

\section{Synthetic Data Augmentation Protocol}
\label{sec:supp_downstream_relation_prediction}

This section specifies the protocol of the synthetic data augmentation experiment: the candidate filtering, the predicate-stratified selector, the relation head, the metrics, and the results of the stricter variant.

\subsection{Candidates}

Every generator is trained on the 1{,}186 real training graphs and sampled well in excess of the dose size. Generated boxes are clipped to the unit image, and a graph is rejected when it has no node, a node lacks a predicted box, or clipping leaves a box without positive extent. Predicted self-relations are dropped, since the task contains only ordered pairs of distinct nodes. A candidate is \emph{ontology-valid} when every positive triplet it contains lies in the valid-triplet support $\mathcal S$, and graphs with zero positive edges count as ontology-valid. The support $\mathcal S$ is the paper's single definition of a valid triplet, taken over the dataset because every real annotation must count as valid, including the held-out structures that Discovery counts. It lists 28 positive instrument--action--anatomy triplet types with no frame, box, or count information. The filter uses $\mathcal S$ only to reject candidates, identically for every generator, so no held-out graph, box, or frequency enters generator or relation-head training.

Two candidate collections are built per generator, namely all ontology-valid graphs and the \emph{stricter} collection, which additionally removes every candidate isomorphic to a real training graph under the structural identity of \cref{sec:supp_metrics}. The ontology-valid collections hold 96{,}289 \ours, 15{,}213 DeFoG, 26{,}354 DiGress, and 299{,}772 DiffuseSG graphs, and the stricter collections hold 12{,}280, 10{,}037, 10{,}473, and 10{,}051 graphs, respectively. The \ours candidates consist of 100{,}000 draws from the full-split masked-source model, divided equally across $\eta\in\{0,25,50\}$.

\subsection{Predicate-stratified selection}

A \emph{dose} is the set of 1{,}186 selected graphs a generator contributes to relation-head training, matching the number of real training graphs. The same deterministic selector is applied to every generator and both collections. It counts the positive-edge occurrences of each predicate in the collection and assigns every graph to the least frequent predicate it contains, breaking ties in the fixed order dissect, retract, grasp, clip, coagulate; graphs with zero positive edges form a separate stratum. Within each of the six strata, candidates keep their original order, and at most two candidates with the same discrete structure are initially admitted. The selector takes one candidate from every nonempty stratum per pass until the dose is filled, raising the per-structure limit one step at a time only when the admitted candidates are exhausted. Every selected candidate is a distinct generator draw, and selection reads only the generated predicates, the discrete structures, the ontology check, and, for the stricter collection, the training structures.

The \ours candidates pool three stochasticity settings, $\eta\in\{0,25,50\}$: the selector runs independently inside each $\eta$ collection, with the dose split across them in a fixed $5{:}1{:}2$ ratio. For a fixed generator and collection, the identical dose is used in real-plus-synthetic and synthetic-only training.

\subsection{Relation head}

For node $i$, let $e_i$ be its 11-dimensional one-hot class vector, $b_i=(c_{x,i},c_{y,i},w_i,h_i)$ its normalized box, and $c_i=(c_{x,i},c_{y,i})$ its center. For source node $i$ and distinct destination node $j$, the 36-dimensional input is
\begin{equation}
  \begin{aligned}
  x_{ij}=\Bigl[
  &e_i,\; e_j,\; b_i,\; b_j,\; c_i-c_j,\\
  &\log\tfrac{w_i}{w_j},\; \log\tfrac{h_i}{h_j},\;
  \operatorname{IoU}(b_i,b_j),\; \lVert c_i-c_j\rVert_2
  \Bigr].
  \end{aligned}
\end{equation}
The relation head is a small multilayer perceptron trained with cross-entropy over the six relation labels. Each training pass over the graphs includes every positive pair and a fresh sample, without replacement, of at most five no-relation pairs per positive pair. Validation uses every ordered pair of the 367 real validation graphs, and the checkpoint with the lowest validation cross-entropy is retained. Each condition, the real graphs alone, the real graphs plus one dose, or one dose alone, is trained 15 times independently; the selected dose is fixed across these runs.

\subsection{Metrics}

Testing uses all 6{,}544 ordered pairs from the 289 real test graphs: 407 positive pairs and 6{,}137 no-relation pairs. The test supports are 120 for Dissect, 241 for Retract, 8 for Grasp, 36 for Clip, and 2 for Coagulate. The predicted relation is the label with the largest logit. Per-predicate precision, recall, and F1 use the standard definitions, with a zero denominator giving a value of zero. Positive macro-F1 averages F1 over the five predicates. Rare-action F1 averages F1 over the three predicates least frequent in the real training split: Grasp, Clip, and Coagulate, with 64, 113, and 25 training edges. For edge AUROC, each pair receives the score $1-p_{ij}(\text{no-relation})$ with binary target positive versus no-relation; ties receive half credit, and the metric integrates over all score thresholds. Every reported entry is the mean and sample standard deviation over the 15 runs.

\subsection{Stricter variant results}

\Cref{tab:supp_aug_strict} reports the stricter variant, in which every candidate isomorphic to a real training graph is removed before selection. \ours has the largest mean in all three metrics within both training regimes.

\begin{table}[t]
  \centering
  \small
  \setlength{\tabcolsep}{1.1pt}
  \begin{tabular}{lccc}
    \toprule
    Training data & Macro-F1$\uparrow$ & Rare-F1$\uparrow$ & AUROC$\uparrow$ \\
    \midrule
    Real only & 0.435 $\pm$ 0.010 & 0.241 $\pm$ 0.006 & 0.9925 $\pm$ 0.0004 \\
    \midrule
    Real + \ours & \textbf{0.481 $\pm$ 0.022} & \textit{0.316 $\pm$ 0.036} & \textbf{0.9924 $\pm$ 0.0004} \\
    Real + DeFoG & 0.424 $\pm$ 0.011 & 0.235 $\pm$ 0.004 & 0.9920 $\pm$ 0.0007 \\
    Real + DiGress & 0.461 $\pm$ 0.018 & 0.282 $\pm$ 0.022 & \textit{0.9922 $\pm$ 0.0005} \\
    Real + DiffuseSG & 0.455 $\pm$ 0.025 & 0.285 $\pm$ 0.042 & 0.9911 $\pm$ 0.0007 \\
    \midrule
    \ours only & \textit{0.478 $\pm$ 0.029} & \textbf{0.357 $\pm$ 0.032} & 0.9897 $\pm$ 0.0008 \\
    DeFoG only & 0.359 $\pm$ 0.024 & 0.226 $\pm$ 0.004 & 0.9870 $\pm$ 0.0012 \\
    DiGress only & 0.451 $\pm$ 0.035 & 0.315 $\pm$ 0.022 & 0.9884 $\pm$ 0.0006 \\
    DiffuseSG only & 0.435 $\pm$ 0.024 & 0.300 $\pm$ 0.042 & 0.9856 $\pm$ 0.0008 \\
    \bottomrule
  \end{tabular}
  \caption{Downstream relation prediction under the stricter variant, with every candidate isomorphic to a real training graph removed before selection: macro-F1, rare-action F1, and edge AUROC as mean $\pm$ standard deviation over 15 runs. Best value per column among rows using synthetic graphs in bold, second best in italics.}
  \label{tab:supp_aug_strict}
\end{table}

\section{Cross-Modal Conditional Generation Protocol}
\label{sec:supp_conditional}

This section specifies the protocol of the cross-modal conditional generation experiments: the conditional sampler shared by the two directions, the semantics-from-geometry evaluation on Endoscapes-SG201, and the geometry-from-semantics evaluation on COCO-stuff. Both directions run unconditional checkpoints under a clock that moves along one boundary edge of the $(t,\tilde t)$ square. Holding one modality clean fixes the correspondence between generated and annotated nodes, so every generated label or box is compared with the annotation at the same node or pair.

\subsection{Conditional sampler}

Both directions use the masked-source model with $\eta=0$ and $K=128$ sampling steps on a cosine-spaced time grid. For \emph{semantics from geometry}, the continuous time is fixed at one and the box inputs are the annotated boxes of the test graph throughout, while the discrete CTMC runs from the all-mask state to $t=1$. For \emph{geometry from semantics}, the discrete time is fixed at one and the label inputs are the annotated node classes and the complete pair-label map throughout, while the boxes run from the continuous source to $\tilde t=1$ under the box ODE. In both directions, each test graph receives one draw.

\subsection{Semantics from geometry on Endoscapes-SG201}

Let $\hat c_i$ and $\hat r_{ij}$ be the generated node classes and pair labels, and $c_i$, $r_{ij}$ the annotations. Node accuracy is the fraction of test nodes with $\hat c_i=c_i$, and pair accuracy the fraction of ordered pairs with $\hat r_{ij}=r_{ij}$. Positive recall is the fraction of positive pairs whose exact annotated predicate is reproduced, and the false-positive rate is the fraction of no-relation pairs that receive a positive label.

Two baselines are reported. \emph{Majority class} predicts every node as the most frequent training node class. \emph{Class-pair frequency} counts, over all ordered pairs of distinct nodes in the training graphs, the number $n(a,b,r)$ of pairs with source class $a$, destination class $b$, and relation label $r$, including no-relation; the prediction for test pair $(i,j)$ is $\arg\max_r n(c_i,c_j,r)$ computed from the annotated test classes, and a class pair unseen in training predicts no-relation. This baseline receives the annotated node classes, which the model must itself infer from the boxes.

\subsection{Geometry from semantics on COCO-stuff}

Each COCO-stuff~\citep{caesar2018coco} scene graph carries one of 171 classes and a normalized bounding box per node, and a dense directed edge map: every ordered pair of distinct nodes carries one of six geometric predicates, and the two directions of a pair are mutually inverse (above/below, left of/right of, inside/surrounding). Samples with inverse-inconsistent edge maps are dropped. The retained splits contain 113{,}259 training graphs, 5{,}000 validation graphs carved from the training data, and 4{,}999 test graphs, the official validation split. A model with the same architecture is trained on this training split. Evaluation uses a uniformly drawn subset of 1{,}024 test graphs.

\paragraph{Constraint-satisfaction metric.}
The edge labels of these scene graphs were derived from box geometry by the sg2im dataset construction~\citep{johnson2018image}, so a conditioned relation map is a set of geometric constraints that generated boxes can objectively satisfy or violate. Only the precomputed edge maps are distributed with the graphs, so scoring uses a reconstruction of the sg2im rule, and every row, including ground truth, is scored under the identical rule. For ordered pair $(i,j)$, with box centers $(c_x,c_y)$ and the vertical axis pointing down:
\begin{enumerate}
  \item if box $i$ strictly contains box $j$ on all four sides, the predicate is \emph{surrounding};
  \item else if box $j$ strictly contains box $i$, the predicate is \emph{inside};
  \item else let $\theta=\operatorname{atan2}(c_{y,i}-c_{y,j},\,c_{x,i}-c_{x,j})$: the predicate is \emph{left of} when $\theta\ge3\pi/4$ or $\theta\le-3\pi/4$, \emph{above} when $-3\pi/4\le\theta<-\pi/4$, \emph{right of} when $-\pi/4\le\theta<\pi/4$, and \emph{below} otherwise, with the earlier clause winning boundary ties.
\end{enumerate}
Satisfaction is the fraction of conditioned pairs whose recomputed predicate equals the conditioned one. Per-group satisfaction conditions on the annotated predicate group, and the two directions of each inverse pair are reported together, because the annotations are inverse-consistent and the rule is inverse-symmetric up to boundary ties.

The rule operates in the normalized coordinates the graphs are distributed in. Applied to the ground-truth test boxes, it reproduces the annotations at 89.1\% overall, 99.9\% on the containment predicates and 86--90\% on the angle predicates; the ground-truth row is the measured ceiling of the metric, and model satisfaction is a lower bound on true constraint satisfaction.

\paragraph{Baseline.}
\emph{Class-marginal boxes} replaces every test node's box by a box drawn uniformly from the training boxes of its ground-truth class, independently per node. This baseline has correct class-conditional box statistics and is blind to the conditioned relations; the gap between it and the model isolates how much of the layout is dictated by the relation map rather than by class-typical box positions.

\section{Anomaly Detection Protocol}
\label{sec:supp_anomaly}

This section specifies the complete protocol of the anomaly detection experiment: the reduced training split and hard negatives, the construction of the corrupted graphs, the \ours scoring rule, the kernel-density adapter that maps each method's features to one scalar score, and the baselines.

\subsection{Detector training split and hard negatives}

The \emph{positive-triplet support} of a set of graphs is the set of triplets $(o_i,r_{ij},o_j)$ carried by its positive edges (\cref{sec:supp_metrics}); the dataset-wide support is exactly $\mathcal S$.

All learned detectors are trained on the same reduced training split, and all count-based baselines estimate their frequencies from that split. We remove every training graph containing at least one of the three held-out triplets (hook, dissect, cystic artery), (clipper, clip, cystic artery), and (grasper, grasp, gallbladder). This removes 171 of the 1{,}186 training graphs and leaves 1{,}015; the validation and test splits remain unchanged. Let $\mathcal S_{\mathrm{red}}$ be the positive-triplet support of these 1{,}015 graphs.

A \emph{hard negative} is an unmodified test graph containing at least one positive triplet outside $\mathcal S_{\mathrm{red}}$; 65 of the 289 test graphs are hard negatives. They are valid Endoscapes-SG201 annotations~\citep{kim2025holistic}, so a detector must distinguish a synthetic edit from a genuine but training-unseen structure.

\subsection{Corruption construction}

For each source graph and corruption type, we enumerate every admissible edit and sample one uniformly. The replacement label or predicate must differ from the original. Bounding boxes and all tokens outside the selected edit remain unchanged. A source graph is omitted for a corruption type when its candidate set is empty.

\paragraph{Node relabeling.}
Replace one node class. Every positive triplet incident to that node after the replacement must belong to $\mathcal S$.

\paragraph{Relation relabeling.}
Replace the predicate on one positive directed edge. The resulting triplet must belong to $\mathcal S$.

\paragraph{Edge insertion.}
Select an ordered, non-self pair currently carrying the no-relation label and replace it with a predicate for which the resulting triplet belongs to $\mathcal S$.

\vspace{2pt}
One realization per split is drawn once and held fixed. The test realization contains 289 node relabelings, 228 relation relabelings, and 271 edge insertions; the validation realization contains 367, 262, and 321, respectively.

\subsection{\ours detector}

The detector is the masked-source \ours model trained on the reduced split; the reported checkpoint minimizes the clean-validation total loss.

\paragraph{Per-token anomaly evidence.}
For a graph $G$ with $n$ nodes, \ours scores the $n$ node labels and all $n(n-1)$ directed, non-self pair labels, \ie, $D=n^2$ discrete tokens in total. To score token $d$, we mask that token alone, keep every bounding box observed ($\tilde t=1$), and evaluate at discrete noising time
\begin{equation}
    t^\star = \operatorname{clip}\!\left(1-\frac{1}{n^2},\,10^{-4},\,0.9999\right),
\end{equation}
the clipped one-mask time $\kappa^{-1}(1-1/D)$ under the linear schedule. The token anomaly evidence is the negative log posterior probability of the label $s^d$ present in the graph,
\begin{equation}
    a_d(G) = -\log p_\theta\!\left(s^d \mid G_{\setminus d}\right),
\end{equation}
\ie, the negative of that token's contribution to the scene-graph pseudo-log-likelihood. A larger value means that the observed token is less compatible with the rest of the graph.

\paragraph{Token calibration and multiplicity correction.}
We separate token evidence into node labels, positive pairs, and no-relation pairs. For group $g$, let $\mathcal C_g$ be the pooled scores of all tokens in that group across the 367 clean validation graphs. The one-sided, finite-sample-smoothed tail probability of score $a$ is
\begin{equation}
    p_g(a) =
    \frac{1+\sum_{c\in\mathcal C_g}\mathbf 1[c\ge a]}
         {|\mathcal C_g|+1}.
\end{equation}
The comparison is inclusive, so calibration scores tied with $a$ count in the tail. For a graph containing $m_g$ tokens in group $g$, let $p_{\min,g}$ be the smallest token tail probability. Its \v{S}id\'ak-corrected feature is
\begin{equation}
    z_g(G)=
    -\log\!\left(1-\left(1-p_{\min,g}\right)^{m_g}\right).
\end{equation}
An empty token group receives feature value zero. The correction accounts for the fact that large graphs provide more opportunities for an extreme token score. \ours supplies the adapter with four features,
\begin{equation}
    x_{\mathrm{SF}}(G)=
    \left[
    z_{\mathrm{node}},\,
    z_{\mathrm{pos}},\,
    z_{\mathrm{norel}},\,
    \max_d a_d(G)
    \right].
\end{equation}
The uncorrected maximum retains the magnitude of the strongest individual token. This complements the multiplicity-corrected features when an edit also changes a group's token count, as edge insertion does.

\subsection{Kernel-density adapter}

The adapter maps each method's native feature vector $x(G)$ to one scalar anomaly score, giving methods with different feature dimensions and numerical scales the same validation-fitted likelihood-ratio construction.

Four diagonal Gaussian kernel density estimators (KDEs) are fitted: $q_0(x)$ from the 367 clean validation graphs, and $q_N(x)$, $q_R(x)$, $q_E(x)$ from the validation node relabelings, relation relabelings, and edge insertions, respectively. To determine the diagonal bandwidth, we concatenate these four validation sets, giving $N=1{,}317$ feature vectors, and remove constant feature dimensions. If $d_x$ dimensions remain and $s_r$ is the pooled population standard deviation of dimension $r$, its bandwidth is
\begin{equation}
    h_r(b)=b\,s_r\,N^{-1/(d_x+4)}.
\end{equation}
For class $k$ with validation feature vectors $\{x_i^{(k)}\}_{i=1}^{n_k}$, the implemented density, up to a normalization factor shared by all four classes, is
\begin{equation}
    q_k(x)=
    \frac{1}{n_k}
    \sum_{i=1}^{n_k}
    \exp\!\left[
    -\frac{1}{2}
    \sum_{r=1}^{d_x}
    \left(\frac{x_r-x_{i,r}^{(k)}}{h_r(b)}\right)^2
    \right].
\end{equation}
The shared factor cancels in each log likelihood ratio
\begin{equation}
    \ell_k(G)=\log q_k(x(G))-\log q_0(x(G)),
    \quad k\in\{N,R,E\},
\end{equation}
and the reported anomaly score is
\begin{equation}
    S(G)=
    \max_{k\in\{N,R,E\}}
    \left[\ell_k(G)+\delta_k\right].
\end{equation}
Only relative offsets matter, so $\delta_R=0$. KDE sample points always come from validation, and equal positive and negative scores receive half credit in the AUROC. The \ours adapter uses $b=0.75$ and offsets $(\delta_N,\delta_R,\delta_E)=(1.5,0,0.75)$.

\subsection{Baselines}

Each baseline uses the same reduced training split, validation and test corruption sets, KDE definition, and AUROC evaluation. The adapter configuration is stated with each method as $b$ and $(\delta_N,\delta_R,\delta_E)$.

\paragraph{Lookup.}
Let $n(t)$ be the number of reduced-training occurrences of positive triplet $t$, and let $N_T$ be the total number of positive triplet instances in the reduced split. Its rarity score is $-\log(\tilde n(t)/N_T)$, where $\tilde n(t)=n(t)$ for an observed triplet and $0.5$ otherwise. A positive pair receives its triplet rarity, a node receives the maximum rarity of its incident positive triplets, and a no-relation pair receives zero. These token scores produce the same three \v{S}id\'ak features and global maximum used by \ours. The adapter uses $b=0.5$ and offsets $(1.5,0,-0.25)$.

\paragraph{Co-action.}
An acting node is a node that is the subject of at least one positive edge. For each graph, this baseline forms the unordered class pairs among acting nodes and returns the largest $-\log(\tilde n(p)/N_P)$, where $n(p)$ counts reduced-training graphs containing pair $p$, $N_P$ is the total number of counted co-action pairs, and an unseen pair has pseudo-count $0.5$. Graphs with fewer than two acting nodes receive zero. This scalar is its only KDE feature. The adapter uses $b=1$ and offsets $(0.5,0,0)$.

\paragraph{WL-kNN.}
The Weisfeiler--Lehman~\citep{shervashidze2011weisfeiler} five-nearest-neighbor baseline starts from node classes and performs two directed, predicate-aware refinement rounds. A refined node label contains its previous label and the sorted predicate and neighbor-label multisets for incoming and outgoing edges. Counts from the initial labels and both refined rounds form a graph vector. The native anomaly feature is the mean Euclidean distance to the five nearest reduced-training vectors. The adapter uses $b=0.5$ and offsets $(0.75,0,2)$.

\paragraph{OCGIN.}
The one-class graph isomorphism network~\citep{zhao2023using} embeds each graph by typed message passing: node inputs are the 11-class one-hot vector and the four normalized box coordinates, five directed adjacency channels represent the positive predicates, and mean node readouts from all layers are concatenated. The center is fixed to the mean reduced-training embedding, and training minimizes the mean squared distance to that center. The squared distance to the center is the scalar KDE feature. The adapter uses $b=1.5$ and offsets $(0,0,0)$.

\paragraph{D3PM.}
D3PM~\citep{austin2021structured} is trained on the reduced split; the checkpoint minimizing the clean-validation total loss is used. Per-graph cross-entropy and variational-bound estimates, averaged over 64 time draws, are the two KDE features. The adapter uses $b=0.75$ and offsets $(1,0,0)$.

\paragraph{DiGress.}
DiGress~\citep{vignac2023digress} is trained on the reduced split; the checkpoint minimizing the clean-validation negative log likelihood is used. Node and edge cross-entropies, each averaged over 64 time draws, are its two KDE features. The adapter uses $b=0.75$ and offsets $(-1.5,0,0)$.

\paragraph{DeFoG.}
DeFoG~\citep{qin2024defog} is trained on the reduced split; the checkpoint minimizing the clean-validation weighted total loss is used. Node and edge cross-entropies, each averaged over 64 time draws, are its two KDE features. The adapter uses $b=1.5$ and offsets $(0.5,0,-2)$.

\paragraph{DiffuseSG.}
DiffuseSG~\citep{xu2025diffusesg} is trained on the reduced split; the checkpoint minimizing the clean-validation total loss is used. Node and adjacency denoising losses, each averaged over 64 noise draws, are its two KDE features. The adapter uses $b=2$ and offsets $(-0.25,0,-2)$.

\section{Reference-Free VLM Evaluation}
\label{sec:sgp}

Vision-language models (VLMs) are increasingly applied to surgical scene understanding, including instrument detection, action recognition, and scene graph prediction~\citep{zeng2025surgvlm}. Evaluating their structured outputs is difficult: reference scene-graph annotations require expert clinicians per frame, which makes large-scale reference-based evaluation expensive and rules it out entirely at new procedures, institutions, or datasets where no annotations exist. Scene graphs are a natural testbed for this kind of evaluation because they encode not isolated labels but the compositional structure of a scene: which instruments are present, which anatomical structures they act on, and through which actions. A VLM that understands a surgical scene should produce graphs whose structure is consistent with the rules governing real surgery, and the learned prior can score that consistency directly.

The scoring transfers pseudo-log-likelihood sentence scoring from masked language models~\citep{salazar2020masked} to scene graphs: there, each word of a sentence is masked in turn and predicted from context, and the average log-probability measures how internally consistent the sentence is under the learned language distribution; here, the tokens are node labels and directed pair labels, and the learned distribution is the \ours prior over surgical scenes.

Concretely, each VLM prediction is scored with the same per-token conditionals used as anomaly evidence (\cref{sec:supp_anomaly}): for a predicted graph with $n$ nodes, the $n$ node labels and the $n(n-1)$ directed pair labels are masked one at a time and evaluated at the one-mask time with the predicted bounding boxes observed. SG-PLL averages the resulting log-probabilities over all $D=n^2$ tokens; its node and edge components are the same averages restricted to the node tokens and to the pair tokens, respectively. A VLM is ranked by the mean SGP over its predictions, with mean SG-PLL and its components reported for error attribution, and the ground-truth test annotations are scored identically. Graphs contain at most eight nodes, so scoring one prediction takes at most 64 forward passes, negligible next to VLM inference.

Compared with reference-based metrics, which compare a prediction against a single ground-truth annotation node by node and edge by edge, SGP evaluates every token in the context of the full predicted graph. This captures compositional errors that pointwise metrics miss: a graph in which each individual prediction is common but the combination is surgically impossible can still score well against a reference, yet receives a high SGP. The node--edge decomposition further attributes a model's errors to entity recognition or to relational reasoning. Finally, the score requires only the trained prior and the VLM's outputs, so it extends to unannotated images where reference-based evaluation is unavailable.

\section{Reproducibility Details}
\label{sec:supp_reproducibility}

The code will be made available. Experiments were run with Python~3.12.13, PyTorch~2.11.0, CUDA~13.0, bfloat16 automatic mixed precision, and \texttt{torch.compile} in \texttt{max-autotune} mode. The training runs used one NVIDIA GeForce RTX~5090 GPU with 34~GB memory, 64 CPU cores, and 270~GB host memory.

\Cref{tab:supp_config} lists the three main \ours configurations: the uniform-source Endoscapes-SG201 configuration used in the generation benchmark, the masked-source Endoscapes-SG201 configuration used for synthetic augmentation, semantics-from-geometry completion, anomaly detection (retrained on the reduced split), and VLM evaluation, and the masked-source COCO-stuff configuration used for geometry-from-semantics completion. All models use the official splits (or the reduced split for anomaly detection), Muon for hidden matrix parameters, AdamW for the remaining parameters, warmup to the peak learning rates followed by cosine decay, and an exponential moving average of the parameters. The uniform-source generation hyperparameters were selected against the validation split over 1{,}000 trials, 500 of random search followed by 500 of tree-structured Parzen estimation. The baselines are trained on the same training split with the hyperparameters of their released implementations, with checkpoint selection by validation loss added to each. The remaining training runs are described alongside the respective experiments.

\begin{table}[t]
  \centering
  \small
  \setlength{\tabcolsep}{3pt}
  \begin{tabular}{lccc}
    \toprule
    & \multicolumn{2}{c}{Endoscapes-SG201} & COCO-stuff \\
    \cmidrule(lr){2-3}\cmidrule(l){4-4}
    & Uniform & Masked & Masked \\
    \midrule
    Node slots & 8 & 8 & 32 \\
    Layers & 5 & 5 & 5 \\
    Node width & 80 & 80 & 80 \\
    Pair width & 64 & 64 & 64 \\
    Node-attention heads & 5 & 5 & 5 \\
    Pair-attention heads & 4 & 4 & 4 \\
    Dropout & 0.1 & 0.1 & 0.1 \\
    Epochs & 500 & 500 & 750 \\
    Batch size & 64 & 64 & 256 \\
    Muon learning rate & $10^{-1}$ & $10^{-3}$ & $2{\times}10^{-3}$ \\
    AdamW learning rate & $1.3{\times}10^{-4}$ & $10^{-3}$ & $2{\times}10^{-3}$ \\
    Weight decay & $4.8{\times}10^{-5}$ & $10^{-1}$ & $1.4{\times}10^{-3}$ \\
    Warmup epochs & 108 & 25 & 1 \\
    Cosine decay floor & 0.11 & 0.1 & 0.1 \\
    EMA decay & 0.9932 & 0.9988 & 0.9988 \\
    Self-conditioning prob.\ & 0.95 & 0.9 & 0.9 \\
    $\lambda_{\mathrm{edge}}$ & 7.07 & 1 & 1 \\
    $\lambda_{\mathrm{box}}$ & 1.26 & 5 & 5 \\
    $\lambda_{\mathrm{GIoU}}$ & 0.005 & 1 & 1 \\
    Box prior std.\ dev.\ & 1.823 & 0.5 & 0.5 \\
    Time range & \multicolumn{3}{c}{$[10^{-4},\,1{-}10^{-4}]$} \\
    Categorical scheduler & linear & linear & linear \\
    Seed & 42 & 42 & 42 \\
    \bottomrule
  \end{tabular}
  \caption{Configurations of the \ours models across the generation benchmark (Endoscapes uniform), the masked-source Endoscapes tasks, and COCO-stuff geometry-from-semantics completion.}
  \label{tab:supp_config}
\end{table}

The model can be trained on Endoscapes-SG201 for 500 epochs in approximately 1 minute after the initial \texttt{torch.compile} startup. Sampling a batch of 2{,}048 graphs took approximately 1.7 seconds and required a peak GPU memory usage of 0.57 GiB.

\section{Architecture Specification}
\label{sec:supp_architecture}

This section gives the per-block equations of the Native Flow Graph Transformer shown in Figure~3 of the main paper. For a graph with $N$ active nodes, the network maintains a node track $\mathbf{x}\in\mathbb{R}^{(N+1)\times d_n}$, where slot $0$ is a learnable global scene token $\mathbf{g}_0\in\mathbb{R}^{d_n}$ and slots $1,\dots,N$ correspond to the active nodes, together with a directed pair track $\mathbf{e}\in\mathbb{R}^{N\times N\times d_e}$ over ordered distinct pairs $(i,j)$ with $i\neq j$. In our Endoscapes-SG201 and COCO-stuff models, $L=5$, $d_n=80$, $d_e=64$, $h_n=5$ node-attention heads ($d_h^n=16$), $h_e=4$ pair-attention heads ($d_h^e=16$), $d_r=d_{\mathrm{tm}}=64$, $K_{\mathrm{box}}=4$, and dropout is $0.1$.

\subsection{Time conditioning and AdaLN-Zero}

The label time $t$ and box time $\tilde t$ are embedded separately with sinusoidal encodings $\phi(s)=[\sin(s\boldsymbol{\omega}),\,\cos(s\boldsymbol{\omega})]\in\mathbb{R}^{d_n}$, where $\omega_m = 2\pi\cdot 10000^{-m/(d_n/2 - 1)}$ for $m=0,\dots,d_n/2-1$. A two-layer SiLU MLP fuses the concatenation into the shared conditioning vector
\begin{equation}
  \mathbf{c} = \mathrm{MLP}_{\mathrm{time}}\bigl([\phi(t);\,\phi(\tilde t)]\bigr)\in\mathbb{R}^{4 d_n}.
\end{equation}
Every sublayer and coupling modulates its normalized input with AdaLN-Zero~\citep{peebles2023scalable},
\begin{equation}
  \mathrm{AdaLN}(\mathbf{h},\mathbf{c})
  = \mathrm{LN}(\mathbf{h})\odot\bigl(\mathbf{1}+\boldsymbol{\gamma}(\mathbf{c})\bigr)
  + \boldsymbol{\beta}(\mathbf{c}),
\end{equation}
where each sublayer learns its own linear projection from $\mathbf{c}$ to shift $\boldsymbol{\beta}(\mathbf{c})$, scale $\boldsymbol{\gamma}(\mathbf{c})$, and residual gate $\boldsymbol{\alpha}(\mathbf{c})$, all initialized to zero so each block starts near the identity.

\subsection{Input embeddings and self-conditioning}

Each noisy box $\mathbf{b}_i=(c_{x,i},c_{y,i},w_i,h_i)$ is clamped to $\hat{\mathbf{b}}_i=\mathrm{clip}(\mathbf{b}_i,\varepsilon,1-\varepsilon)$ before computing pairwise geometric features. For each active node $i\in\{1,\dots,N\}$, we embed its noisy object token and sum it with a two-layer SiLU MLP over $\mathbf{b}_i$ and its dyadic Fourier features $\bigl\{\sin(2\pi\cdot 2^k \mathbf{b}_i),\,\cos(2\pi\cdot 2^k \mathbf{b}_i)\bigr\}_{k=0}^{K_{\mathrm{box}}-1}$, then prepend $\mathbf{g}_0$. For each ordered pair $(i,j)$ with $i\neq j$, we sum the noisy relation token embedding with a two-layer SiLU MLP over the six-dimensional pairwise box geometry vector
\begin{equation}
  \begin{aligned}
    \mathbf{g}_{ij} = \Bigl[
      &\Delta c_x,\; \Delta c_y,\;
      \sqrt{\Delta c_x^2 + \Delta c_y^2 + \varepsilon}, \\
      &\log\tfrac{\hat w_j+\varepsilon}{\hat w_i+\varepsilon},\;
      \log\tfrac{\hat h_j+\varepsilon}{\hat h_i+\varepsilon},\;
      \mathrm{IoU}(\hat{\mathbf{b}}_i,\hat{\mathbf{b}}_j)
    \Bigr],
  \end{aligned}
\end{equation}
where $(\Delta c_x,\Delta c_y)=(\hat c_{x,j}-\hat c_{x,i},\,\hat c_{y,j}-\hat c_{y,i})$. When self-conditioning is enabled, linear projections of the previous pass's node logits and edge logits and the shared box embedding of the previous pass's predicted boxes are added to the corresponding node and pair inputs. Dropout and input LayerNorm produce $\mathbf{x}^{(0)}$ and $\mathbf{e}^{(0)}$.

\subsection{Per-block updates}

Each of the $L$ blocks updates $(\mathbf{x},\mathbf{e})$ through seven sequential sublayers, with dropout applied inside each residual branch.

\paragraph{Pair-biased node self-attention.}
Given $\tilde{\mathbf{x}}=\mathrm{AdaLN}(\mathbf{x},\mathbf{c})$ and $\tilde{\mathbf{e}}=\mathrm{AdaLN}(\mathbf{e},\mathbf{c})$, $\tilde{\mathbf{x}}$ is projected to $h_n$ heads of queries, keys, and values $(\mathbf{q}_i^{(h)},\mathbf{k}_i^{(h)},\mathbf{v}_i^{(h)})\in\mathbb{R}^{d_h^n}$, with LayerNorm applied to queries and keys. A zero-initialized linear map on $\tilde{\mathbf{e}}_{ij}$ yields per-head attention biases $b_{ij}^{(h)}\in\mathbb{R}$, pair values $\mathbf{u}_{ij}^{(h)}\in\mathbb{R}^{d_h^n}$, and sigmoid gates $g_{ij}^{(h)}\in(0,1)$ (all zero on self-pairs and slots incident to the global token). Head $h$ computes
\begin{equation}
  \begin{aligned}
    w_{ij}^{(h)} &= \operatorname{softmax}_{j\in\{0,\dots,N\}}\!\left(
      \frac{\langle \mathbf{q}_i^{(h)},\mathbf{k}_j^{(h)}\rangle}{\sqrt{d_h^n}}
      + b_{ij}^{(h)}
    \right), \\
    \mathbf{a}_i^{(h)} &= \sum_{j=0}^{N} w_{ij}^{(h)}\bigl(\mathbf{v}_j^{(h)} + g_{ij}^{(h)}\mathbf{u}_{ij}^{(h)}\bigr),
  \end{aligned}
\end{equation}
and updates $\mathbf{x}\leftarrow\mathbf{x}+\boldsymbol{\alpha}_{\mathrm{attn}}(\mathbf{c})\odot W_O[\mathbf{a}^{(1)};\dots;\mathbf{a}^{(h_n)}]$.

\paragraph{Node SwiGLU FFN.}
With $\tilde{\mathbf{x}}=\mathrm{AdaLN}(\mathbf{x},\mathbf{c})$ and linear projections $(\mathbf{u},\mathbf{v})=W_1^n\tilde{\mathbf{x}}\in\mathbb{R}^{4d_n}\times\mathbb{R}^{4d_n}$,
\begin{equation}
  \mathbf{x}\leftarrow\mathbf{x}
  +\boldsymbol{\alpha}_{\mathrm{ffn}}^n(\mathbf{c})\odot
  W_2^n\bigl(\mathrm{SiLU}(\mathbf{u})\odot\mathbf{v}\bigr).
\end{equation}

\paragraph{Node-to-pair outer-product injection.}
With $\tilde{\mathbf{x}}=\mathrm{AdaLN}(\mathbf{x},\mathbf{c})$, each active node is projected to source and target vectors $(\mathbf{s}_i,\mathbf{t}_i)\in\mathbb{R}^{d_r}\times\mathbb{R}^{d_r}$, updating every ordered pair $(i,j)$ ($i\neq j$) by
\begin{equation}
  \mathbf{e}_{ij}\leftarrow\mathbf{e}_{ij}
  +\boldsymbol{\alpha}_{n\to e}(\mathbf{c})\odot
  W_{n\to e}\bigl(\mathbf{s}_i\odot\mathbf{t}_j\bigr).
\end{equation}

\paragraph{Triangle multiplicative updates.}
Following~\citet{jumper2021highly}, two bias-free multiplicative updates refine the pair track. From $\tilde{\mathbf{e}}=\mathrm{AdaLN}(\mathbf{e},\mathbf{c})$, the outgoing update projects each valid pair to $(\mathbf{a}_{ij},\mathbf{b}_{ij})\in\mathbb{R}^{d_{\mathrm{tm}}}\times\mathbb{R}^{d_{\mathrm{tm}}}$ (zero on diagonal and padded entries) and contracts over intermediate nodes $k$:
\begin{equation}
  \mathbf{e}_{ij}\leftarrow\mathbf{e}_{ij}
  +\boldsymbol{\alpha}_{\mathrm{out}}(\mathbf{c})\odot
  W_o^{\mathrm{out}}\!\left(
    \frac{1}{\sqrt{N}}\sum_{k=1}^{N}\mathbf{a}_{ik}\odot\mathbf{b}_{kj}
  \right).
\end{equation}
The incoming update has the same form with separate parameters and contracts over shared incoming sources, $\frac{1}{\sqrt{N}}\sum_{k=1}^{N}\mathbf{a}_{ki}\odot\mathbf{b}_{kj}$.

\paragraph{Pair axial attention.}
Two multi-head self-attention layers with $h_e$ heads, QK-LayerNorm, and AdaLN-Zero modulation refine the pair track along rows and columns. Row attention lets $\mathbf{e}_{ij}$ attend over all valid pairs $(i,k)$ sharing source node $i$, and column attention lets $\mathbf{e}_{ij}$ attend over all valid pairs $(k,j)$ sharing target node $j$.

\paragraph{Pair SwiGLU FFN.}
A SwiGLU feed-forward sublayer of inner width $4d_e$ with AdaLN-Zero modulation updates $\mathbf{e}$ identically to the node FFN.

\paragraph{Pair-to-node pooling.}
With $\tilde{\mathbf{e}}=\mathrm{AdaLN}(\mathbf{e},\mathbf{c})$, each active node $i\in\{1,\dots,N\}$ aggregates its outgoing and incoming pair states,
\begin{equation}
  \mathbf{z}_i = \frac{1}{N-1+\varepsilon}\left[
    \sum_{j\neq i}\tilde{\mathbf{e}}_{ij}\;;\;
    \sum_{j\neq i}\tilde{\mathbf{e}}_{ji}
  \right]\in\mathbb{R}^{2d_e},
\end{equation}
and updates $\mathbf{x}_i\leftarrow\mathbf{x}_i+\boldsymbol{\alpha}_{e\to n}(\mathbf{c})\odot W_{e\to n}\mathbf{z}_i$, leaving the global token unchanged.

\subsection{Output heads and equivariance}

After $L$ blocks, final LayerNorm layers followed by linear heads map $\mathbf{x}_i^{(L)}$ ($i=1,\dots,N$) to object-class logits (giving $p_\theta^d$ for $d\in\mathcal D_n$ after softmax) and clean-box predictions $m_\theta^{\mathrm C}\in\mathbb{R}^4$, and map $\mathbf{e}_{ij}^{(L)}$ ($i\neq j$) to directed relation logits (giving $p_\theta^d$ for $d\in\mathcal D_e$ after softmax). Because no positional encoding is assigned to node slots and every sublayer acts symmetrically across node indices, the full network is permutation-equivariant with respect to node ordering.

\bibliography{ref}